\documentclass[10pt,twocolumn,letterpaper]{article}

\usepackage[pagenumbers]{cvpr} 

\usepackage{cuted} 

\usepackage{tabularx}
\usepackage{colortbl}
\usepackage{multirow}

\usepackage{pifont}
\newcommand{\cmark}{\ding{51}} 

\usepackage{algorithm}
\usepackage{algpseudocode}
\newcolumntype{C}{>{\centering\arraybackslash}X}

\usepackage{currfile} 

\usepackage{caption} 

\usepackage{amsthm}
\newtheorem{proposition}{Proposition}

\newif\ifshowfigure
\showfiguretrue

\definecolor{cvprblue}{rgb}{0.21,0.49,0.74}
\definecolor{zfblue}{RGB}{0,0,255}
\usepackage[pagebackref,breaklinks,colorlinks,allcolors=cvprblue]{hyperref}

\def\confName{CVPR}
\def\confYear{2027}

\title{Keep What the Answer Needs: Visual Variational Token Compression for Vision-Language Models}

\author{
Xiao Liang$^{1*}$ \quad
Wenjie Yang$^{2*}$ \quad
Yuyu Guo$^{2}$ \quad
Lei Lei$^{2}$ \quad
Linchao Zhu$^{1}$ \quad
Hang Yu$^{3}$\\[4pt]
$^{1}$Zhejiang University \qquad
$^{2}$Ant Group \qquad
$^{3}$Tencent\\
{\tt\small 22521125@zju.edu.cn}
}

\begin{document}
\maketitle
\begingroup
\renewcommand\thefootnote{*}%
\footnotetext{Equal contribution.}%
\endgroup
\begin{abstract}
Visual token compression reduces the inference cost of vision-language models (VLMs) while preserving task-relevant information. 
We revisit this problem from a source-coding perspective. In rate--distortion terms, what a compressor must retain is dictated by the message the receiver decodes---in VLMs, the answer---yet existing compressors are answer-blind: they map visual and textual inputs to deterministic point estimates trained only through indirect gradients from the language model, often collapsing onto redundant visual cues under tight budgets. Bits-back coding prescribes the remedy: an answer-aware encoder during training, an answer-free prior at inference, coupled by a KL rate that is finite only for a probabilistic latent.
We introduce Visual Variational Token Compression (VIVA), the first compressor that infers compact visual distributions from ground-truth answers during training. VIVA pairs an answer-conditioned variational posterior with an image-and-question prior under a unified dual-path likelihood bound and minibatch aggregate regularization. At inference, the posterior is discarded, and deterministic prior-mean tokens compete with raw visual tokens under a single budget via greedy coverage selection. Across LLaVA-1.5-7B, LLaVA-NeXT-7B, and Qwen2.5-VL-7B, VIVA achieves the highest mean score at every budget, retaining over 98\% of uncompressed performance while cutting visual tokens by 80\%--88.9\%.
\end{abstract}

\section{Introduction}
\label{sec:introduction}
Vision-language models (VLMs) condition text generation on visual tokens extracted from images~\cite{liu2023llava,liu2024llava15}. To capture fine details, modern VLMs employ multi-crop tiling~\cite{liu2024llavanext} or dynamic resolution~\cite{bai2025qwen25vl}, encoding a single image into thousands of tokens. Due to quadratic attention complexity, these tokens dominate prefill latency and key--value (KV) cache memory.
Visual token selection keeps a subset of existing tokens~\cite{alvar2025divprune,chen2024fastv,dong2026mmtok} but permanently discards evidence outside that subset under tight budgets. Learned compression instead synthesizes a few tokens that consolidate many original features~\cite{li2025tokenpacker,yang2025visionzip,yao2024deco}, and can be paired with selected raw tokens so that global summaries and local details share one budget.

\begin{figure}[t]
    \centering
    \ifshowfigure
        \includegraphics[width=\linewidth]{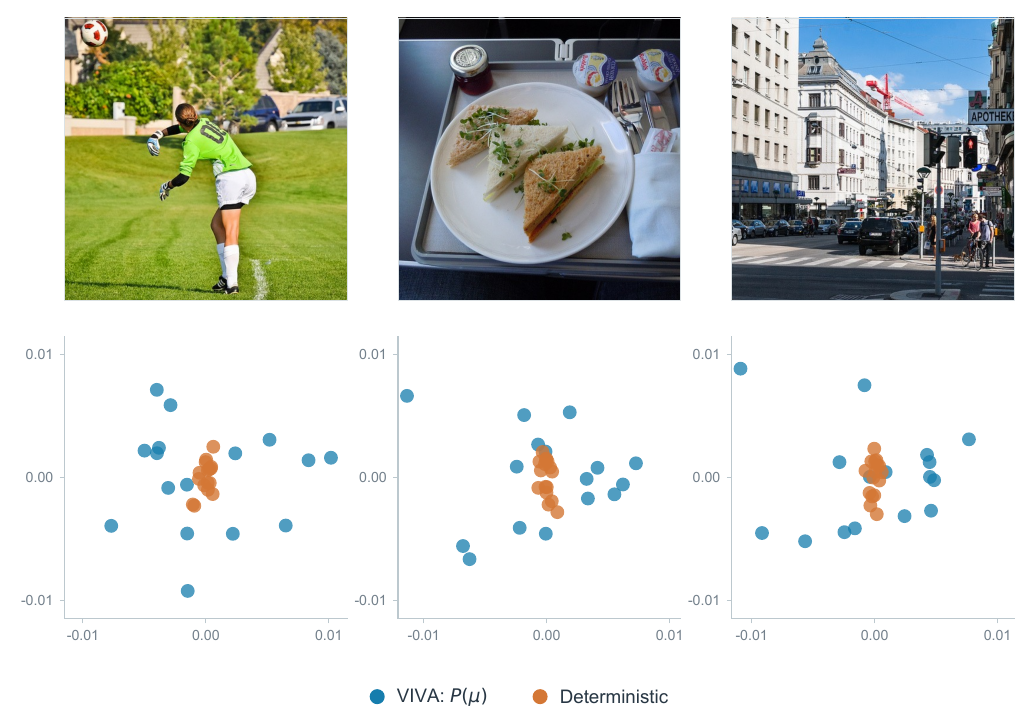}
    \else
        \fbox{\parbox[c][5cm][c]{\linewidth}{\centering Figure placeholder}}%
    \fi
    \vspace{-6pt}
    \caption{Centered PCA projections of 16 compressed tokens under a tight budget, comparing our VIVA prior mean with a deterministic compression baseline.}
    \vspace{-10pt}
    \label{fig:teaser_latent_distribution}
\end{figure}

Yet learned compression raises a fundamental question: when condensing hundreds or thousands of visual tokens into $K$ latent tokens, what information should they encode? In information theory, what a compressor must retain is dictated by the message the receiver needs to reconstruct. In visual question answering, given side information $x = (q, v)$ consisting of the question $q$ and the image $v$, the receiver is the language model and the target message is the answer $a$.
Existing visual token reduction methods are nevertheless \emph{answer-blind} at the bottleneck: training-free methods rely on attention or feature diversity~\cite{alvar2025divprune,chen2024fastv,dong2026mmtok}, while learned compressors~\cite{dai2023instructblip,li2023blip2,takezoe2026learnpruner,yang2025visionzip} feed only $(q, v)$ into the compressor and receive answer supervision solely through indirect language modeling gradients. 
Without access to the message, a compressor under a tight budget tends to encode what is visually dominant rather than what the answer requires: with 16 tokens, all compressed tokens of one deterministic baseline nearly coincide in centered PCA projections (Fig.~\ref{fig:teaser_latent_distribution}), indicating severe query redundancy.

Letting the compressor see the answer is easy during training but impossible at test time, where $a$ is unknown. Coding theory has a standard solution for exactly this asymmetry. In bits-back coding~\cite{hinton1993keeping,townsend2019practical}, a lossless compression scheme for variational autoencoders (VAEs),
the sender draws a latent code $z$ from a posterior that sees the message, the receiver decodes it under a prior that does not, and the expected net code length equals the negative evidence lower bound (ELBO). Applied to VQA with $x$ as side information, this prescribes an answer-conditioned posterior $q_\phi(z \mid a, x)$ for training and an answer-free prior $p_\theta(z \mid x)$ for inference, with the rate $D_{\mathrm{KL}}(q_\phi \,\|\, p_\theta)$ transferring answer-informed evidence from the former to the latter. This rate is finite only if $z$ is stochastic: between distinct point estimates (Dirac deltas) the KL divergence is infinite, so a deterministic compressor cannot be trained this way. Table~\ref{tab:compressor_answer_ablation} confirms this. 

Guided by this view, we introduce Visual Variational Token Compression (VIVA), the first visual token compressor trained with an answer-conditioned posterior. Query-based prior and posterior compressors parameterize Gaussian distributions over $K$ latent tokens. To make the prior effective at test time, we augment the conditional ELBO with two theoretically grounded terms: (1) a prior next-token prediction (NTP) loss forming a unified dual-path variational bound on the marginal answer log-likelihood (Proposition~\ref{prop:hybrid_bound}); and (2) minibatch aggregate manifold regularization anchoring the mixture of conditional priors toward $\mathcal{N}(0, I)$ without penalizing mutual information $I_\theta(X; Z)$ (Proposition~\ref{prop:aggregate}). At inference, the posterior is discarded: prior-mean latent tokens and raw visual tokens compete for budget $B$ via greedy coverage selection, retaining raw tokens only for uncovered fine-grained details.
Our main contributions are:
\vspace{-4pt}
\begin{itemize}\setlength{\itemsep}{1pt}\setlength{\parskip}{0pt}\setlength{\parsep}{0pt}
    \item \textbf{Answer-informed variational compression:} Connecting bits-back coding to VLM token reduction, we propose VIVA to infer compact visual distributions from ground-truth answers via a variational posterior and distill them into a test-time prior.
    \item \textbf{Principled dual-path and aggregate objective:} We develop a theoretically grounded objective combining ELBO, prior NTP, and aggregate KL regularization, paired with a greedy coverage selector where latent and raw tokens share a single budget $B$.
    \item \textbf{State-of-the-art efficiency--accuracy trade-off:} Across three VLM architectures and ten benchmarks under fixed and dynamic resolutions, VIVA achieves the highest mean normalized score at every budget.
\end{itemize}
\vspace{-4pt}

\vspace{-3pt}
\section{Related Work}
\vspace{-3pt}

\subsection{Variational Autoencoders}
\vspace{-2pt}
Variational autoencoders (VAEs)~\cite{kingma2013vae} learn continuous latent spaces by maximizing the evidence lower bound (ELBO), which in information theory is equivalent to minimizing the expected net message length in bits-back coding~\cite{hinton1993keeping,townsend2019practical}. 
Viewing the ELBO as distortion plus rate further connects VAEs to rate--distortion theory and learned image compression~\cite{alemi2018fixing,balle2017end}.
Conditional VAEs (CVAEs)~\cite{sohn2015learning} extend this to conditional generation by using a target-informed posterior during training to guide an input-only prior via KL divergence for target-free inference. While image CVAEs model pixel variations, VIVA formulates a conditional variational bottleneck in \emph{answer space}---treating the answer as the target message and $(q,v)$ as side information---and augments CVAE training with a dual-path likelihood bound and aggregate manifold regularization~\cite{hoffman2016elbo,zhao2019infovae}.

\vspace{-3pt}
\subsection{Visual Token Reduction for VLMs}
\vspace{-2pt}

\noindent\textbf{Visual token selection.} 
Selection methods reduce cost by retaining a subset of existing visual tokens~\cite{v2drop2026,feather2025,crop2025,transprune2026,objectprune2026,lvpruning2025,topv2025}.
Training-free approaches rank tokens via intra-LLM attention ~\cite{chen2024fastv,zhang2024sparsevlm}, feature diversity or duplication ~\cite{alvar2025divprune,wen2025dart}, zeroth-order sensitivity~\cite{kim2026zooprune}, or query-conditioned coverage ~\cite{zhang2025cdpruner,dong2026mmtok}, whereas learned selectors such as LearnPruner~\cite{takezoe2026learnpruner} train pruning masks before or inside the LLM~\cite{meteor2025,twig2025,evocomp2026,covipal2025,atp2025}.
Yet all selection methods are bounded by the kept subset: under tight budgets, critical cues carried solely by discarded tokens are permanently lost.

\noindent\textbf{Deterministic token compression.} 
Compression methods consolidate multiple visual features into fewer synthesized tokens~\cite{dynamicvlm2025,unicompress2026,pvc2025,hybrid2026} via Q-Former queries~\cite{li2023blip2,dai2023instructblip}, multi-level packing~\cite{li2025tokenpacker}, adaptive pooling~\cite{yao2024deco}, or hybrid token keeping and merging~\cite{shang2025prumerge,yang2025visionzip,pumer2023,prunevid2025,duet2026}. However, these compressors are \emph{answer-blind} at the bottleneck and output \emph{deterministic point estimates}.

\noindent\textbf{Variational token compression.} 
Recently, IF-Prune~\cite{ifprune2026} and DiViCo~\cite{wang2025divico} introduced variational objectives into token reduction, yet neither performs answer-informed latent compression. IF-Prune uses a proxy variational bottleneck on $(q,v)$ to score token entropy for hard pruning. 
DiViCo predicts Gaussian residuals for top-attention tokens inside an LLM layer; however, its encoder conditions on vision alone and pulls every instance toward $\mathcal{N}(0,I)$, explicitly penalizing mutual information $I(X;Z)$ (Proposition~\ref{prop:aggregate}). In contrast, VIVA infers compact latent distributions from the ground-truth answer during training, distills them into a question-conditioned prior with batch-level aggregate regularization, and lets latent and raw tokens compete under a unified coverage budget.

\section{Method}
\begin{figure*}[t]
  \centering
  \ifshowfigure
    \includegraphics[width=\textwidth]{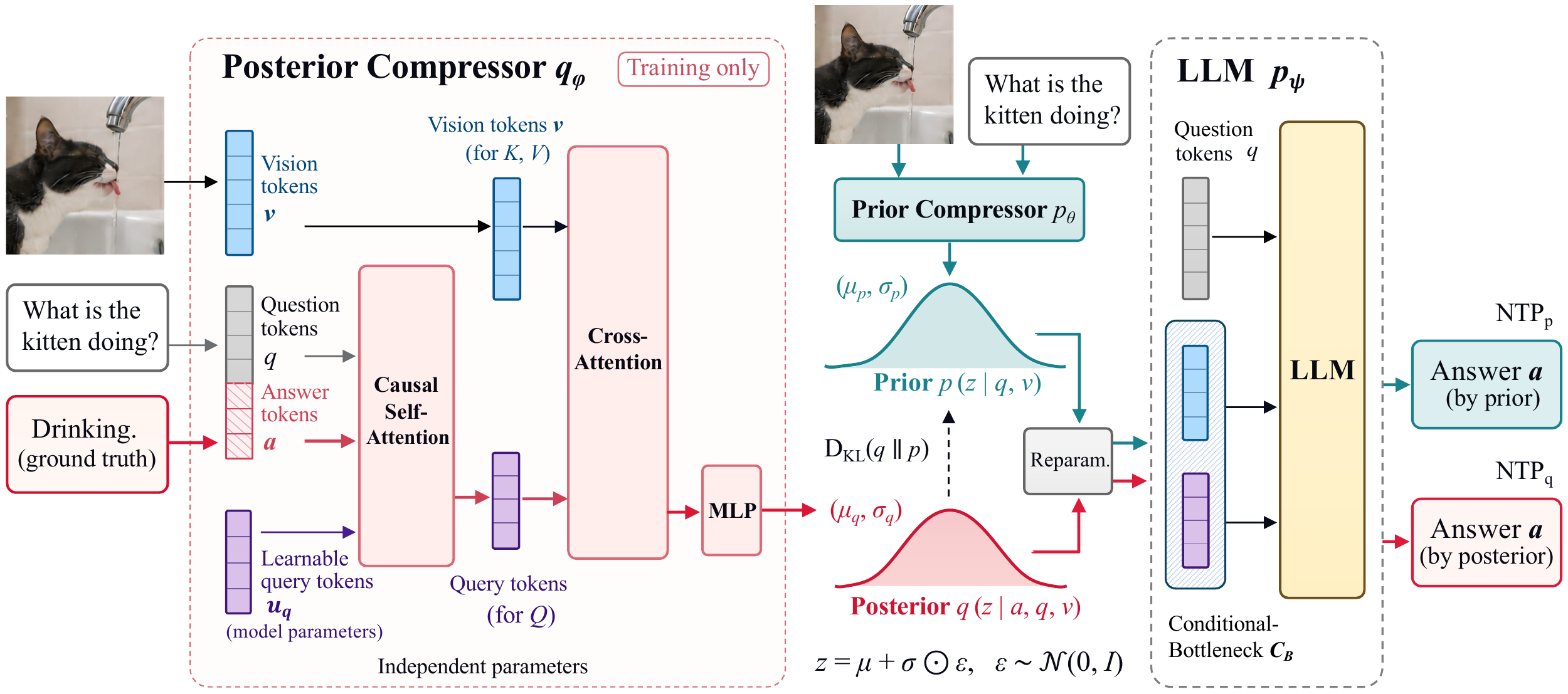}
  \else
    \fbox{\parbox[c][7.0cm][c]{\textwidth}{\centering Figure placeholder}}%
  \fi
  \caption{\textbf{Method overview of VIVA.} VIVA pairs an answer-aware posterior $q_\phi$ and question-conditioned prior $p_\theta$ with a budgeted bottleneck $\mathcal{C}_B$ under KL alignment and a dual-path objective ($\text{NTP}_q, \text{NTP}_p$).}

  \label{fig:gvtc_method_main}
\end{figure*}

We first formalize the coding view of Section~1 as a conditional rate--distortion problem (Sec.~\ref{sec:rd}), whose three implications structure the rest of the method: a budgeted interface through which the code reaches the language model at both training and deterministic test time (Sec.~\ref{sec:interface}), an answer-aware posterior paired with an answer-free prior (Sec.~\ref{sec:posterior}), and a unified objective that makes the prior directly usable for inference (Sec.~\ref{sec:gvtc_training}). Figure~2 gives an overview.

\subsection{Visual Token Compression as Conditional Rate--Distortion}
\label{sec:rd}
Let $q$ be a question, $a=(a_1,\dots,a_T)$ its ground-truth answer, and $I$ the input image. A frozen vision encoder $E$ and the VLM's multimodal projector $h$ map the image into $N$ visual tokens $v = h(E(I)) \in \mathbb{R}^{N\times d}$ in the LLM embedding space, and $x=(q,v)$ denotes the observed input. A compressor encodes $x$ into a latent $z\in\mathbb{R}^{K\times d_z}$ of $K$ tokens, from which the language model, the receiver, decodes the answer through a likelihood $f_\Theta(a\mid x,z)$.

Following rate--distortion analyses of latent-variable models~\cite{alemi2018fixing,balle2017end}, we distinguish an answer-aware encoder $q_\phi(z\mid a,x)$, available only during training, from an answer-free prior $p_\theta(z\mid x)$, the only compressor available at test time. The \emph{distortion} is the expected answer code length under the encoder, and the \emph{rate} is the extra cost of describing $z$ under the prior instead of the encoder:
\begin{align}
\min\;\;& \underbrace{\mathbb{E}_{q_\phi(z\mid a,x)}\!\big[-\log f_\Theta(a\mid x,z)\big]}_{\text{distortion } \mathcal{D}} \nonumber \\
&+\;\beta\,\underbrace{D_{\mathrm{KL}}\!\big(q_\phi(z\mid a,x)\,\|\,p_\theta(z\mid x)\big)}_{\text{rate } \mathcal{R}} .
\label{eq:rd}
\end{align}
At $\beta=1$, Eq.~\eqref{eq:rd} is the negative conditional ELBO, which by bits-back coding~\cite{hinton1993keeping,townsend2019practical} is the expected net code length (in nats) of communicating $a$ when $x$ is shared side information; $\beta$ moves the solution along the rate--distortion curve~\cite{alemi2018fixing}. Eq.~\eqref{eq:rd} has three implications for visual token compression.




\noindent\textbf{(i) The answer defines relevance:} measuring $\mathcal{D}$ on $a$ means $z$ need only retain answer-relevant evidence. 

\noindent\textbf{(ii) Answer-blind is zero-rate:} setting $q_\phi=p_\theta$ gives $\mathcal{R}=0$, reducing Eq.~\eqref{eq:rd} to prior distortion trained only by indirect gradients (Fig.~\ref{fig:teaser_latent_distribution}).

\noindent\textbf{(iii) Finite rate requires stochasticity:} distinct Dirac deltas yield $\mathcal{R}=\infty$, motivating Gaussian latents (Sec.~\ref{sec:posterior}).

\subsection{A Budgeted Conditional-Bottleneck Interface}
\label{sec:interface}

The latent $z$ of Eq.~\eqref{eq:rd} reaches the language model through a fixed visual token budget, which is the physical channel of our code. A shared latent projector $g:\mathbb{R}^{d_z}\to\mathbb{R}^{d}$ maps each latent token into the LLM embedding space, yielding $K$ compressed tokens $g(z)\in\mathbb{R}^{K\times d}$.

Because compact latent tokens primarily consolidate high-level, global semantics, a tight latent budget may still omit fine-grained local details (e.g., dense text or small objects). Under a total visual token budget $B$ ($B\le N$), we therefore construct a unified \emph{conditional-bottleneck interface} $\mathcal{C}_B(x,z)$ by selecting a mixture of projected latent tokens and original visual tokens:
\begin{align}
&\mathcal{C}_B(x,z)=\big[v_{S_v(x,z)};\, g(z)_{S_z(x,z)}\big]\in\mathbb{R}^{B\times d}, \nonumber \\
&\quad |S_v(x,z)|+|S_z(x,z)|=B,
\label{eq:gvtc_interface}
\end{align}
where $S_v(x,z)\subset\{1,\ldots,N\}$ and $S_z(x,z)\subset\{1,\ldots,K\}$ are index sets selected from the combined candidate pool $\{g(z)_k\}_{k=1}^{K}\cup\{v_j\}_{j=1}^{N}$. Following the multimodal coverage formulation of MMTok~\cite{dong2026mmtok}, we greedily select $B$ tokens that maximize marginal coverage gains over question and visual targets while preserving their original order, so that raw tokens are retained strictly for fine-grained details missed by the latent summaries (exact coverage formulation and selection procedure in Appendix~\ref{app:gvtc_algorithm}). 
At inference, the posterior is discarded and the interface operates deterministically by evaluating $\mathcal{C}_B(x,\mu_p(x))$ at the prior mean $\mu_p(x)$, without sampling overhead.

Conditioned on a realization of $z$, the autoregressive language model $p_\psi$ generates the answer using only the question $q$ and the $B$-token interface $\mathcal{C}_B(x,z)$. Let $f_\Theta(a\mid x,z)=\prod_{t=1}^{T}p_\psi(a_t\mid a_{<t},q,\mathcal{C}_B(x,z))$ denote the conditional answer likelihood, where $\Theta=\{\theta,\psi,g,h\}$ collects all generative parameters. Marginalizing over the unobserved latent representation yields our generative objective in the downstream answer space:
\begin{equation}
P_\Theta(a\mid x) = \int f_\Theta(a\mid x,z)\,p_\theta(z\mid x)\,dz.
\label{eq:gvtc_marginal}
\end{equation}
Eq.~\eqref{eq:gvtc_marginal} is the likelihood that the deployed receiver assigns to the answer; its negative logarithm is the code length that Eq.~\eqref{eq:rd} upper-bounds.


\subsection{Answer-Guided Variational Compression}
\label{sec:posterior}

\noindent\textbf{The answer-aware encoder as the sender.} During training, the ground-truth answer $a$ reveals what visual evidence is required, preventing queries from collapsing onto dominant background features. By Bayes' rule, conditioning our generative model on the observed answer yields the exact posterior over the latent visual representation:
\begin{equation}
P_\Theta(z\mid a,x) = \frac{f_\Theta(a\mid x,z)\,p_\theta(z\mid x)}{P_\Theta(a\mid x)}.
\label{eq:gvtc_exactposterior}
\end{equation}
Because the marginal likelihood $P_\Theta(a\mid x)$ is intractable, we approximate $P_\Theta(z\mid a,x)$ with the answer-conditioned variational posterior $q_\phi(z\mid a,x)$ of Eq.~\eqref{eq:rd}. In the coding view it is the sender's encoder, which knows the message, while $p_\theta(z\mid x)$ is the receiver's prior; the rate term distills answer-sufficient visual semantics from the former into the latter.

Following implication (iii) of Sec.~\ref{sec:rd}, we parameterize both as diagonal Gaussians, so that the rate $D_{\mathrm{KL}}(q_\phi\|p_\theta)$ is finite and available in closed form. 

\noindent\textbf{Query-based distributional parameterization.} 
Both the prior compressor $p_\theta$ and posterior compressor $q_\phi$ share an identical query-based architecture with separate parameters. Each compressor maintains $K$ learnable query tokens $u_r\in\mathbb{R}^{K\times d}$, where $r\in\{p,q\}$ denotes the prior or posterior path. For the posterior, we apply causal self-attention to the concatenated sequence $[q;a;u_q]$, enabling the queries to absorb both question context and answer-dependent evidence. The prior applies the same causal self-attention to $[q;u_p]$, conditioning strictly on the question. 

The resulting query states then retrieve visual information from the full sequence $v$ via cross-attention (with $v$ as keys and values). Finally, an MLP head maps each attended query state to a token-wise mean $\mu_r\in\mathbb{R}^{K\times d_z}$ and diagonal variance $\sigma_r^2\in\mathbb{R}_{>0}^{K\times d_z}$, parameterizing factorized Gaussian distributions over the latent tokens:
\begin{align}
p_\theta(z\mid x) &= \mathcal{N}\!\left(\mu_p, \operatorname{diag}(\sigma_p^2)\right), \nonumber \\
q_\phi(z\mid a,x) &= \mathcal{N}\!\left(\mu_q, \operatorname{diag}(\sigma_q^2)\right).
\label{eq:gvtc_gaussians}
\end{align}
During training, latent tokens are sampled via the reparameterization trick: $z_r = \mu_r + \sigma_r \odot \epsilon_r$ with $\epsilon_r \sim \mathcal{N}(0,I)$ for $r\in\{p,q\}$. Both paths project their latents through the shared $g$ and feed the resulting interface $\mathcal{C}_B(x,z_r)$ into the same answer generator $p_\psi$, ensuring that the prior and posterior shape a unified compact representation space.

\subsection{Unified Dual-Path Objective and Manifold Regularization}
\label{sec:gvtc_training}


\noindent\textbf{Dual-path supervision.} 
Applying Jensen's inequality to Eq.~\eqref{eq:gvtc_marginal} yields the standard negative evidence lower bound (ELBO), which consists of the posterior next-token prediction (NTP) loss $\mathrm{NTP}_q$ and the posterior--prior KL alignment cost:
\begin{align}
\mathrm{NTP}_q(x,a) &= \mathbb{E}_{z_q\sim q_\phi(z\mid a,x)}\big[-\log f_\Theta(a\mid x,z_q)\big] \nonumber \\
&= -\mathbb{E}_{q_\phi}\!\left[\sum_{t=1}^{T}\log p_\psi\big(a_t \mid a_{<t}, q, \mathcal{C}_B(x,z_q)\big)\right], \nonumber \\
C(x,a) &= D_{\mathrm{KL}}\big(q_\phi(z\mid a,x)\,\|\,p_\theta(z\mid x)\big).
\label{eq:gvtc_elbo_terms}
\end{align}
$\mathrm{NTP}_q$ and $C(x,a)$ are exactly the distortion and rate of Eq.~\eqref{eq:rd} at $\beta=1$. Averaged over answers, the rate includes both the conditional information carried by $z$ about $a$ and any mismatch between the aggregated posterior and the prior.

Eq.~\eqref{eq:rd} measures distortion under the sender's posterior, whereas at test time the receiver decodes from the prior. Although $C(x,a)$ pulls the prior toward the posterior, a finite KL penalty in high-dimensional space can leave residual discrepancies, causing exposure bias once $q_\phi$ is discarded. We therefore also evaluate the distortion of the deployed code, i.e., the same autoregressive likelihood under prior samples:
\begin{equation}
\mathrm{NTP}_p(x,a) = \mathbb{E}_{z_p\sim p_\theta(z\mid x)}\big[-\log f_\Theta(a\mid x,z_p)\big].
\label{eq:gvtc_ntp_p}
\end{equation}
Combining $\mathrm{NTP}_q$ and $\mathrm{NTP}_p$ creates a synergistic dual-path mechanism: the posterior path discovers answer-critical visual cues and guides the latent space via $C(x,a)$, while the prior path directly optimizes the test-time compressor for answer generation.

\noindent\textbf{Global latent manifold regularization.} 
Notice that $C(x,a)$ in Eq.~\eqref{eq:gvtc_elbo_terms} only enforces relative consistency between $q_\phi$ and $p_\theta$ for each individual instance. Because both distributions are parameterized by learnable networks, their shared latent space is unconstrained globally: the means $\mu_p$ can drift arbitrarily far apart while variances $\sigma_p^2$ shrink toward zero, degenerating the probabilistic bottleneck back into an over-confident deterministic point estimate and hurting out-of-distribution (OOD) generalization.

However, naively regularizing each conditional prior $p_\theta(z\mid x)$ toward a standard normal reference $p_0(z)=\mathcal{N}(0,I)$ is detrimental for conditional compression, as formalized below.

\begin{proposition}[Information Erasure vs.\ Aggregate Anchoring]
\label{prop:aggregate}
Let $\mathcal{D}(x)$ be the data distribution and $\bar{p}_\theta(z)=\mathbb{E}_{\mathcal{D}(x)}[p_\theta(z\mid x)]$ denote the marginal (aggregate) prior. For any reference density $p_0(z)$, the expected instance-level KL divergence decomposes exactly as:
\begin{align}
\mathbb{E}_{x\sim\mathcal{D}(x)}\!\Big[D_{\mathrm{KL}}\big(p_\theta(z\mid x)\,\|\,p_0(z)\big)\Big]
&= D_{\mathrm{KL}}\big(\bar{p}_\theta(z)\,\|\,p_0(z)\big) \nonumber \\
&\quad +I_\theta(X;Z),
\label{eq:gvtc_aggregate_identity}
\end{align}
where $I_\theta(X;Z)$ is the mutual information between the input $X=(Q,V)$ and the compressed latent $Z$ under $\mathcal{D}(x)p_\theta(z\mid x)$.
\end{proposition}

\emph{Insight (Proof in Appendix~\ref{sec:gvtc_proof_aggregate}).} Proposition~\ref{prop:aggregate} reveals an information erasure dilemma. Note that two different ``rates'' are involved: $C(x,a)$ is the information $z$ carries about $a$ beyond $x$, which Eq.~\eqref{eq:rd} trades off against distortion, whereas $I_\theta(X;Z)$ is how much $z$ depends on the side information $x$. Because the prior must extract answer-relevant evidence from $x$ at test time, penalizing $D_{\mathrm{KL}}(p_\theta(z\mid x)\|p_0)$ per instance, as in variational information bottleneck regularization~\cite{alemi2017deep}, explicitly minimizes $I_\theta(X;Z)$ and erases exactly the instance-specific visual and textual information the receiver needs. Instead, we isolate and minimize only the aggregate KL term $D_{\mathrm{KL}}(\bar{p}_\theta\|p_0)$, shaping the global latent space into a well-behaved Gaussian ball while allowing individual conditional priors to occupy distinct, informative regions.

In practice, since $\bar{p}_\theta(z)$ over the full dataset is intractable, we approximate it at the minibatch level. Given a minibatch $\mathcal{B}=\{(x_i,a_i)\}_{i=1}^{M}$ gathered across all devices, we define the empirical aggregate prior as a uniform Gaussian mixture:
\begin{align}
\widetilde{p}_\theta(z)
&= \frac{1}{M}\sum_{i=1}^{M} p_\theta(z\mid x_i),\nonumber \\
\mathrm{KL}_{\mathrm{norm}}(\mathcal{B})
&= D_{\mathrm{KL}}\big(\widetilde{p}_\theta(z)\,\|\,p_0(z)\big).
\label{eq:gvtc_batch_aggregate}
\end{align}
Because the KL divergence between a Gaussian mixture $\widetilde{p}_\theta$ and $p_0=\mathcal{N}(0,I)$ lacks a closed-form expression, we estimate it via Monte Carlo sampling. We draw $S$ samples $\{z^{(s)}\}_{s=1}^{S}$ from $\widetilde{p}_\theta(z)$ by uniformly selecting a batch index $i_s\in\{1,\ldots,M\}$ and applying the reparameterization trick: $z^{(s)} = \mu_{p,i_s} + \sigma_{p,i_s}\odot\epsilon^{(s)}$ with $\epsilon^{(s)}\sim\mathcal{N}(0,I)$. The regularizer is then estimated as:
\begin{equation}
\widehat{\mathrm{KL}}_{\mathrm{norm}}(\mathcal{B})
= \frac{1}{S}\sum_{s=1}^{S}\big[
\log\widetilde{p}_\theta(z^{(s)}) - \log p_0(z^{(s)})
\big],
\label{eq:gvtc_mc}
\end{equation}
where $\widetilde{p}_\theta(z^{(s)})$ is evaluated across all $M$ mixture components. Differentiating through the reparameterized sample locations $z^{(s)}$ is strictly necessary: as we prove in Appendix~\ref{sec:gvtc_proof_reparam}, detaching $z^{(s)}$ causes the expected gradient of Eq.~\eqref{eq:gvtc_mc} to vanish identically due to the zero-expectation score function identity.

\noindent\textbf{Overall training objective and theoretical guarantee.} 
Denoting $\langle\cdot\rangle_{\mathcal{B}}$ as the empirical average over minibatch $\mathcal{B}$, our complete training objective combines dual-path prediction, posterior--prior alignment, and global manifold regularization:
\begin{align}
\mathcal{L}_{\mathrm{VIVA}}
&= \Big\langle
\frac{\mathrm{NTP}_p + \omega\,\mathrm{NTP}_q}{1+\omega}
+ \beta\,D_{\mathrm{KL}}(q_\phi\,\|\,p_\theta)
\Big\rangle_{\!\mathcal{B}} \nonumber \\
&\quad + \lambda\,D_{\mathrm{KL}}(\widetilde{p}_\theta\,\|\,p_0),
\label{eq:gvtc_objective}
\end{align}
where $\omega>0$ balances the prior and posterior, $\beta\ge 0$ is the rate--distortion trade-off of Eq.~\eqref{eq:rd}, and $\lambda\ge 0$ weights the global regularizer. Rather than a heuristic combination of losses, $\mathcal{L}_{\mathrm{VIVA}}$ forms a principled variational upper bound on the negative marginal log-likelihood of the answer:

\begin{proposition}[Dual-Path Variational Bound]
\label{prop:hybrid_bound}
Let $\ell(x,a) = -\log P_\Theta(a\mid x)$ be the exact negative conditional log-likelihood in Eq.~\eqref{eq:gvtc_marginal}, and let $\eta = \omega/(1+\omega)\in(0,1)$. The objective $\mathcal{L}_{\mathrm{VIVA}}$ admits the exact decomposition:

\begin{align}
\mathcal{L}_{\mathrm{VIVA}}
&= \Big\langle
\ell(x,a)
+ (1-\eta)D_{\mathrm{KL}}(p_\theta\,\|\,P_\Theta^*) \nonumber \\
&\quad + \eta D_{\mathrm{KL}}(q_\phi\,\|\,P_\Theta^*) + (\beta-\eta)D_{\mathrm{KL}}(q_\phi\,\|\,p_\theta)
\Big\rangle_{\!\mathcal{B}} \nonumber \\
&\quad + \lambda D_{\mathrm{KL}}(\widetilde{p}_\theta\,\|\,p_0),
\label{eq:gvtc_hybrid}
\end{align}

where $P_\Theta^* = P_\Theta(z\mid a,x)$ is the exact posterior from Eq.~\eqref{eq:gvtc_exactposterior}. Consequently, for any $\beta\ge\eta$ and $\lambda\ge 0$, $\mathcal{L}_{\mathrm{VIVA}}$ is a rigorous upper bound on the expected negative log-likelihood: $\mathcal{L}_{\mathrm{VIVA}} \ge \langle\ell(x,a)\rangle_{\mathcal{B}}$.
\end{proposition}

\emph{Insight (Proof in Appendix~\ref{sec:gvtc_proof_hybrid}).} Proposition~\ref{prop:hybrid_bound} unifies all components of VIVA under a single theoretical umbrella: minimizing $\mathcal{L}_{\mathrm{VIVA}}$ simultaneously maximizes the marginal answer likelihood $P_\Theta(a\mid x)$, drives both the inference prior $p_\theta$ and training posterior $q_\phi$ toward the true answer posterior $P_\Theta^*$, and regularizes the global latent geometry via $\lambda D_{\mathrm{KL}}(\widetilde{p}_\theta\|p_0)$.

\begin{table*}[t]
\centering
\scriptsize
\renewcommand{\arraystretch}{0.94}
\setlength{\aboverulesep}{0.18ex}
\setlength{\belowrulesep}{0.18ex}
\setlength{\cmidrulesep}{0.10ex}
\begin{tabularx}{\textwidth}{l|*{9}{C}|C}
\toprule
Method
& GQA
& SQA
& VQA$^{\scriptscriptstyle\mathrm{T}}$
& POPE
& MME
& VQA$^{\scriptscriptstyle\mathrm{v2}}$
& MMB-EN
& MMMU
& SEED
& Rel.$\uparrow$ \\
\midrule

\rowcolor{gray!12}
\multicolumn{11}{c}{
    \textbf{\textit{All 576 Tokens}}
    \,
    \textbf{\textit{(100.0\%)}}
} \\
LLaVA-1.5-7B
& 61.90 & 69.50 & 58.20 & 85.90 & 1862.00
& 78.50 & 64.70 & 36.30 & 58.60 & 100.00\% \\

\midrule
\rowcolor{gray!12}
\multicolumn{11}{c}{
    \textbf{\textit{Retain 192 Tokens}}
    \,
    \textbf{\textit{($\downarrow$ 67\%)}}
} \\
FastV
& 52.70 & 67.30 & 52.50 & 64.80 & 1612.00
& 67.10 & 61.20 & 34.30 & 57.10 & 89.58\% \\

SparseVLM
& 57.60 & 69.10 & 56.10 & 83.60 & 1721.00
& 75.60 & 62.50 & 33.80 & 55.80 & 95.54\% \\

VisionZip
& 59.30 & 68.90 & 57.30 & 85.30 & 1782.60
& 76.80 & 63.00 & 36.60 & 56.40 & 97.86\% \\

DivPrune
& 59.97 & 68.66 & 56.97 & 87.00 & 1762.23
& 76.87 & 62.54 & 35.44 & 58.71 & 97.99\% \\

MMTok
& 60.07 & 68.76 & 57.68 & 86.42 & 1773.86
& 77.11 & 63.40 & 36.33 & 59.21 & 98.70\% \\

VisionZip (ft)$^{\dagger}$
& 60.10 & 68.20 & 57.80
& 84.90 & 1834.00
& 77.40 & 63.40 & 36.20
& 57.10 & 98.40\% \\

MMTok (ft)$^{\dagger}$
& 62.03 & 67.28 & 57.37 & 81.63 & 1823.72
& 78.35 & 61.25 & 37.54 & 59.94 & 98.75\% \\

DiViCo$^{\dagger}$ & 58.14 & 67.53 & 57.03 & 83.42 & 1750.92 & 74.08 & 63.66 & 37.40 & 60.18 & 97.64\% \\

\textbf{VIVA (ours)}$^{\dagger}$
& 62.52 & 67.92 & 57.30 & 81.55 & 1770.25
& 78.65 & 63.14 & 38.25 & 60.62 & \textbf{99.31\%} \\

\midrule
\rowcolor{gray!12}
\multicolumn{11}{c}{
    \textbf{\textit{Retain 128 Tokens}}
    \,
    \textbf{\textit{($\downarrow$ 78\%)}}
} \\
FastV
& 49.60 & 60.20 & 50.60 & 59.60 & 1490.00
& 61.80 & 56.10 & 34.90 & 55.90 & 84.45\% \\

SparseVLM
& 56.00 & 67.10 & 54.90 & 80.50 & 1696.00
& 73.80 & 60.00 & 33.80 & 53.40 & 93.01\% \\

VisionZip
& 57.60 & 68.90 & 56.80 & 83.20 & 1761.70
& 75.60 & 62.00 & 37.90 & 54.90 & 96.83\% \\

DivPrune
& 59.25 & 68.66 & 56.06 & 86.72 & 1718.22
& 75.96 & 62.03 & 35.56 & 56.98 & 96.88\% \\

MMTok
& 59.29 & 68.82 & 57.03 & 86.25 & 1779.14
& 76.35 & 62.29 & 35.67 & 58.59 & 97.84\% \\

VisionZip (ft)$^{\dagger}$
& 58.90 & 68.30 & 57.00
& 83.70 & 1823.00
& 76.60 & 62.60 & 37.30
& 55.80 & 97.67\% \\

MMTok (ft)$^{\dagger}$
& 61.95 & 67.53 & 56.91 & 81.72 & 1779.48
& 78.08 & 60.91 & 38.37 & 59.59 & 98.53\% \\

DiViCo$^{\dagger}$ & 56.71 & 67.63 & 56.53 & 81.58 & 1758.34 & 72.05 & 62.29 & 36.82 & 60.65 & 96.49\% \\

\textbf{VIVA (ours)}$^{\dagger}$
& 62.32 & 67.67 & 57.01 & 81.21 & 1804.46
& 78.32 & 63.49 & 39.43 & 60.16 & \textbf{99.63\%} \\

\midrule
\rowcolor{gray!12}
\multicolumn{11}{c}{
    \textbf{\textit{Retain 64 Tokens}}
    \,
    \textbf{\textit{($\downarrow$ 89\%)}}
} \\
FastV
& 46.10 & 51.10 & 47.80 & 48.00 & 1256.00
& 55.00 & 48.00 & 34.00 & 51.90 & 75.55\% \\

SparseVLM
& 52.70 & 62.20 & 51.80 & 75.10 & 1505.00
& 68.20 & 56.20 & 32.70 & 51.10 & 86.99\% \\

VisionZip
& 55.10 & 69.00 & 55.50 & 77.00 & 1690.00
& 72.40 & 60.10 & 36.20 & 52.20 & 93.11\% \\

DivPrune
& 57.78 & 68.07 & 54.69 & 85.56 & 1674.40
& 74.11 & 59.28 & 35.56 & 55.13 & 94.76\% \\

MMTok
& 58.29 & 69.16 & 56.01 & 85.77 & 1715.33
& 75.20 & 61.17 & 36.11 & 57.15 & 96.58\% \\

VisionZip (ft)$^{\dagger}$
& 57.00 & 68.80 & 56.00
& 80.90 & 1756.00
& 74.20 & 61.50 & 35.60
& 53.40 & 94.95\% \\

MMTok (ft)$^{\dagger}$
& 60.23 & 66.44 & 55.52 & 81.98 & 1769.33
& 76.94 & 60.05 & 37.31 & 58.55 & 96.92\% \\

DiViCo$^{\dagger}$ & 54.14 & 67.87 & 55.64 & 71.03 & 1651.00 & 69.14 & 61.94 & 37.63 & 58.65 & 93.29\% \\

\textbf{VIVA (ours)}$^{\dagger}$
& 60.96 & 67.48 & 55.98 & 80.71 & 1775.99
& 77.25 & 61.94 & 39.32 & 59.52 & \textbf{98.35\%} \\
\bottomrule
\end{tabularx}
\caption{Performance comparison on LLaVA-1.5-7B with different numbers of retained visual tokens. Rel. is the mean normalized score over all nine benchmarks. $^{\dagger}$ marks methods that require training.}
\label{tab:llava15_results}
\vspace{-2em}
\end{table*}

\section{Experiments}
\label{sec:experiments}

\subsection{Experimental Setup}
\label{sec:experimental_setup}

We evaluate VIVA on three VLMs across fixed, high-resolution, and dynamic-resolution settings: LLaVA-1.5-7B~\cite{liu2024llava15} ($N=576$, $B \in \{192, 128, 64\}$), LLaVA-NeXT-7B~\cite{liu2024llavanext} ($N=2880$, $B \in \{640, 320, 160\}$), and Qwen2.5-VL-7B~\cite{bai2025qwen25vl} (retaining 20\%, 10\%, or 5\% of dynamic visual sequences). LLaVA-1.5 is evaluated on nine benchmarks, LLaVA-NeXT on eight, and Qwen2.5-VL on seven, reporting the mean score normalized by the uncompressed baseline. During training, we freeze the vision encoder and jointly optimize all subsequent modules. See Appendix~\ref{app:implementation_details} for implementation details.
At inference, the posterior is discarded, and the conditional-bottleneck interface $C_B(x, \mu_p(x))$ selects from $K = 16$ prior-mean tokens $g(\mu_p(x))$ and $N$ raw visual tokens under budget $B$.
We compare VIVA against three method categories: (1) \textit{intra-LLM attention pruning} (FastV~\cite{chen2024fastv}, SparseVLM~\cite{zhang2024sparsevlm}); (2) \textit{representation-based selection} using diversity, coverage, or sensitivity (DivPrune~\cite{alvar2025divprune}, DART~\cite{wen2025dart}, CDPruner~\cite{zhang2025cdpruner}, MMTok~\cite{dong2026mmtok}, ZOO-Prune~\cite{kim2026zooprune}); and (3) \textit{token merging and learned compression} (VisionZip~\cite{yang2025visionzip}, DiViCo~\cite{wang2025divico}).

\subsection{Main Results}
\label{sec:main_results}

\noindent\textbf{LLaVA-1.5-7B: Comparison across baseline categories.}
Table~\ref{tab:llava15_results} shows that VIVA achieves the best overall performance across all budgets, retaining 98.35\% at $B=64$ ($\downarrow 88.9\%$ tokens).
Breaking down the baselines reveals why each category falls short. First, attention-based methods (FastV, SparseVLM) degrade severely at 64 tokens (75.55\%, 86.99\%) because early-layer attention maps are noisy and suffer from position bias. Second, selection methods (DivPrune, MMTok) are bounded by the kept token subset: discarding nearly 90\% of tokens inevitably drops dispersed visual cues needed for compositional reasoning and multi-discipline understanding, where VIVA leads MMTok by +2.67 on GQA and +3.21 on MMMU. Third, deterministic merging (fine-tuned VisionZip, 94.95\%) relies on answer-blind point estimates, causing queries to collapse onto dominant background features. Notably, selection baselines (DivPrune, MMTok) score higher on POPE and SQA. This occurs because POPE probes coarse object existence and SQA relies heavily on textual context; keeping raw salient patches suffices for object detection without generative abstraction, whereas answer-guided synthesis may slightly smooth out isolated background objects.

\begin{table*}[t]
\centering
\scriptsize
\renewcommand{\arraystretch}{0.94}
\setlength{\aboverulesep}{0.18ex}
\setlength{\belowrulesep}{0.18ex}
\setlength{\cmidrulesep}{0.10ex}
\begin{tabularx}{\textwidth}{l|*{8}{C}|C}
\toprule
Method
& GQA
& SQA
& VQA$^{\scriptscriptstyle\mathrm{T}}$
& POPE
& MME
& VQA$^{\scriptscriptstyle\mathrm{v2}}$
& MMB-EN
& SEED
& Rel.$\uparrow$ \\
\midrule

\rowcolor{gray!12}
\multicolumn{10}{c}{
    \textbf{\textit{All 2880 Tokens}}
    \,
    \textbf{\textit{(100.0\%)}}
} \\
Vanilla
& 64.2 & 70.2 & 61.3 & 86.4 & 1842
& 80.1 & 67.9 & 70.2 & 100.00\% \\

\midrule
\rowcolor{gray!12}
\multicolumn{10}{c}{
    \textbf{\textit{Retain 640 Tokens}}
    \,
    \textbf{\textit{($\downarrow$ 77.8\%)}}
} \\
DART
& 61.3 & 68.2 & 59.5 & 85.0 & 1721
& 78.3 & 64.9 & 67.9 & 96.45\% \\

CDPruner
& 62.6 & 67.9 & 58.4 & 87.3 & 1800
& 79.9 & 66.3 & 68.6 & 97.90\% \\

MMTok
& 62.2 & 68.4 & 58.9 & 86.7 & 1829
& 79.3 & 65.2 & 67.7 & 97.69\% \\

ZOO-Prune
& 62.2 & 67.7 & 58.0 & 86.7 & 1783
& 79.6 & 65.2 & 67.9 & 97.15\% \\

VisionZip (ft)$^{\dagger}$
& 61.2 & 68.1 & 59.9 & 86.0 & 1787
& 79.1 & 65.8 & 66.7 & 97.15\% \\

\textbf{VIVA (ours)}$^{\dagger}$
& 63.5 & 68.0 & 62.3 & 86.5 & 1890
& 80.9 & 66.3 & 69.9 & \textbf{99.78\%} \\

\midrule
\rowcolor{gray!12}
\multicolumn{10}{c}{
    \textbf{\textit{Retain 320 Tokens}}
    \,
    \textbf{\textit{($\downarrow$ 88.9\%)}}
} \\
DART
& 59.5 & 67.5 & 57.6 & 81.0 & 1705
& 75.7 & 64.2 & 64.8 & 93.81\% \\

CDPruner
& 61.6 & 67.8 & 57.4 & 87.2 & 1807
& 78.4 & 65.5 & 67.1 & 96.89\% \\

MMTok
& 60.9 & 67.3 & 56.9 & 85.7 & 1799
& 77.6 & 64.3 & 66.2 & 95.78\% \\

ZOO-Prune
& 61.0 & 67.2 & 57.3 & 85.5 & 1787
& 78.1 & 64.9 & 66.5 & 96.00\% \\

VisionZip (ft)$^{\dagger}$
& 58.9 & 67.5 & 58.8 & 82.5 & 1702
& 76.2 & 63.3 & 63.4 & 93.80\% \\

\textbf{VIVA (ours)}$^{\dagger}$
& 63.1 & 67.8 & 61.1 & 85.8 & 1860
& 80.0 & 66.0 & 68.4 & \textbf{98.66\%} \\

\midrule
\rowcolor{gray!12}
\multicolumn{10}{c}{
    \textbf{\textit{Retain 160 Tokens}}
    \,
    \textbf{\textit{($\downarrow$ 94.4\%)}}
} \\
DART
& 56.8 & 67.8 & 54.9 & 75.3 & 1615
& 72.5 & 62.0 & 60.6 & 89.69\% \\

CDPruner
& 60.8 & 67.5 & 55.4 & 86.8 & 1749
& 76.7 & 64.2 & 65.5 & 95.02\% \\

MMTok
& 60.0 & 67.9 & 54.2 & 83.8 & 1715
& 75.6 & 62.9 & 64.5 & 93.45\% \\

ZOO-Prune
& 59.9 & 67.6 & 55.4 & 83.1 & 1738
& 76.1 & 64.2 & 64.1 & 93.92\% \\

VisionZip (ft)$^{\dagger}$
& 55.2 & 67.9 & 55.0 & 75.8 & 1630
& 71.4 & 58.6 & 58.3 & 88.40\% \\

\textbf{VIVA (ours)}$^{\dagger}$
& 61.7 & 67.6 & 58.4 & 84.6 & 1805
& 78.4 & 65.0 & 66.6 & \textbf{96.48\%} \\
\bottomrule
\end{tabularx}
\caption{Performance comparison on LLaVA-NeXT-7B with different numbers of retained visual tokens. Rel. is the mean normalized score over the eight benchmarks reported in the table. $^{\dagger}$ marks methods that require training.}
\label{tab:llavanext_results}
\vspace{-1em}
\end{table*}

\begin{table*}[t]
\centering
\scriptsize
\renewcommand{\arraystretch}{0.94}
\setlength{\aboverulesep}{0.18ex}
\setlength{\belowrulesep}{0.18ex}
\setlength{\cmidrulesep}{0.10ex}
\begin{tabularx}{\textwidth}{l|*{7}{C}|C}
\toprule
Method
& GQA
& MMB-EN
& MME
& POPE
& VQA$^{\scriptscriptstyle\mathrm{T}}$
& SQA
& OCRBench
& Rel.$\uparrow$ \\
\midrule

\rowcolor{gray!12}
\multicolumn{9}{c}{
    \textbf{\textit{Dynamic Resolution (MinPix = 256 $\times$ 28 $\times$ 28, MaxPix = 2048 $\times$ 28 $\times$ 28)}}
    \,
    \textbf{\textit{(100\%)}}
} \\
Qwen2.5-VL-7B
& 60.48 & 83.25 & 2327 & 86.16 & 77.72 & 87.46 & 83.80 & 100.00\% \\

\midrule
\rowcolor{gray!12}
\multicolumn{9}{c}{
    \textbf{\textit{Fixed Resolution (MinPix = MaxPix = 2048 $\times$ 28 $\times$ 28)}}
} \\
Qwen2.5-VL-7B
& 58.59 & 83.59 & 2339 & 86.09 & 76.64 & 86.91 & 76.60 & 98.16\% \\

\midrule
\rowcolor{gray!12}
\multicolumn{9}{c}{
    \textbf{\textit{Retain 20\% Tokens}}
    \,
    \textbf{\textit{($\downarrow$ 80\%)}}
} \\
DivPrune
& 56.70 & 76.98 & 2163 & 80.59 & 65.86 & 80.91 & 48.10 & 86.77\% \\

MMTok
& 58.09 & 79.30 & 2217 & 82.38 & 70.49 & 81.61 & 59.60 & 91.05\% \\

VisionZip (ft)$^{\dagger}$
& 56.80 & 80.33 & 2174 & 83.38 & 70.43 & 84.23 & 59.50 & 91.22\% \\

\textbf{VIVA (ours)}$^{\dagger}$
& 64.51 & 82.04 & 2085 & 87.23 & 80.69 & 85.67 & 74.10 & \textbf{98.04\%} \\

\midrule
\rowcolor{gray!12}
\multicolumn{9}{c}{
    \textbf{\textit{Retain 10\% Tokens}}
    \,
    \textbf{\textit{($\downarrow$ 90\%)}}
} \\
DivPrune
& 53.43 & 72.85 & 1957 & 74.99 & 59.59 & 79.57 & 37.30 & 79.88\% \\

MMTok
& 55.09 & 74.74 & 2051 & 78.75 & 63.90 & 80.47 & 43.60 & 83.81\% \\

VisionZip (ft)$^{\dagger}$
& 52.47 & 75.60 & 2003 & 78.90 & 63.78 & 82.30 & 36.90 & 82.20\% \\

\textbf{VIVA (ours)}$^{\dagger}$
& 62.84 & 78.95 & 1997 & 86.34 & 76.94 & 83.34 & 61.20 & \textbf{93.15\%} \\

\midrule
\rowcolor{gray!12}
\multicolumn{9}{c}{
    \textbf{\textit{Retain 5\% Tokens}}
    \,
    \textbf{\textit{($\downarrow$ 95\%)}}
} \\
DivPrune
& 49.01 & 65.89 & 1739 & 68.45 & 52.02 & 77.05 & 24.90 & 71.30\% \\

MMTok
& 50.66 & 65.89 & 1796 & 71.35 & 55.95 & 77.19 & 30.70 & 74.25\% \\

VisionZip (ft)$^{\dagger}$
& 46.28 & 67.53 & 1677 & 66.38 & 54.49 & 79.57 & 19.70 & 70.19\% \\

\textbf{VIVA (ours)}$^{\dagger}$
& 59.85 & 74.83 & 1784 & 84.08 & 66.65 & 80.71 & 48.50 & \textbf{85.57\%} \\

\midrule
\rowcolor{gray!12}
\multicolumn{9}{c}{
    \textbf{\textit{0 Tokens}}
    \,
    \textbf{\textit{($\downarrow$ 100\%)}}
} \\
Qwen2.5-VL-7B
& 31.84 & 20.10 & 935 & 0.00 & 38.93 & 71.10 & 1.80 & 35.79\% \\
\bottomrule
\end{tabularx}
\caption{Performance comparison on Qwen2.5-VL-7B under dynamic and fixed resolution with different numbers of retained visual tokens. Rel. averages the seven scores normalized by the uncompressed dynamic-resolution reference. Retention ratios are applied to each example; $^{\dagger}$ marks methods that require training.}
\label{tab:qwen25vl_results}
\vspace{-2em}
\end{table*}

\noindent\textbf{LLaVA-NeXT-7B: Balancing global context and local details.}
On multi-crop inputs ($N = 2880$, Table~\ref{tab:llavanext_results}), VIVA retains 99.78\% and 98.66\% of uncompressed performance at 640 and 320 tokens by filtering out redundant crops while consolidating global semantics.
At $B=160$ (5.6\% retained), diversity-based selection methods (CDPruner, DART) dilute local token density, causing steep drops on OCR-heavy TextVQA (55.4 and 54.9 vs.\ our 58.4). In contrast, VIVA summarizes global context into $K=16$ prior latents, freeing the remaining budget to retain high-resolution patches for dense text.

\begin{table*}[t]
    \centering
    \scriptsize
    \renewcommand{\arraystretch}{0.94}
    \setlength{\tabcolsep}{2pt}
    \setlength{\aboverulesep}{0.18ex}
    \setlength{\belowrulesep}{0.18ex}
    \setlength{\cmidrulesep}{0.10ex}
    \begin{tabularx}{\textwidth}{>{\raggedright\arraybackslash}p{0.27\textwidth}|*{10}{C}|C}
    \toprule
    Method
    & Tokens
    & GQA
    & MMB-EN
    & MME
    & POPE
    & SQA
    & VQA$^{\scriptscriptstyle\mathrm{v2}}$
    & VQA$^{\scriptscriptstyle\mathrm{T}}$
    & MMMU
    & SEED
    & Rel.$\uparrow$ \\
    \midrule
    \textbf{VIVA (ours)}
    & 64 & 60.96 & 61.94 & 1775.99 & 80.71 & 67.48
    & 77.25 & 55.98 & 39.32 & 59.52 & \textbf{98.35\%} \\

    Deterministic ($\mathrm{NTP}_p$)
    & 64 & 60.38 & 60.48 & 1729.04 & 82.02 & 67.67
    & 77.15 & 55.58 & 37.78 & 59.32 & 97.31\% \\

    Deterministic + answer $\ell_1$
    & 64 & 60.96 & 60.05 & 1724.94 & 82.29 & 67.48
    & 76.96 & 55.38 & 37.78 & 59.43 & 97.28\% \\
    \bottomrule
    \end{tabularx}
    \caption{Probabilistic versus deterministic compression on LLaVA-1.5-7B with 64 visual tokens. The deterministic controls use prior NTP, with the answer variant additionally aligning answer-conditioned and question-conditioned latent representations through an $\ell_1$ loss. All unrelated training and token-selection settings are fixed. Rel. is the mean normalized score over nine benchmarks.}
    \label{tab:compressor_answer_ablation}

    \vspace{0.5em}

    \ifshowfigure
        \includegraphics[width=\textwidth]{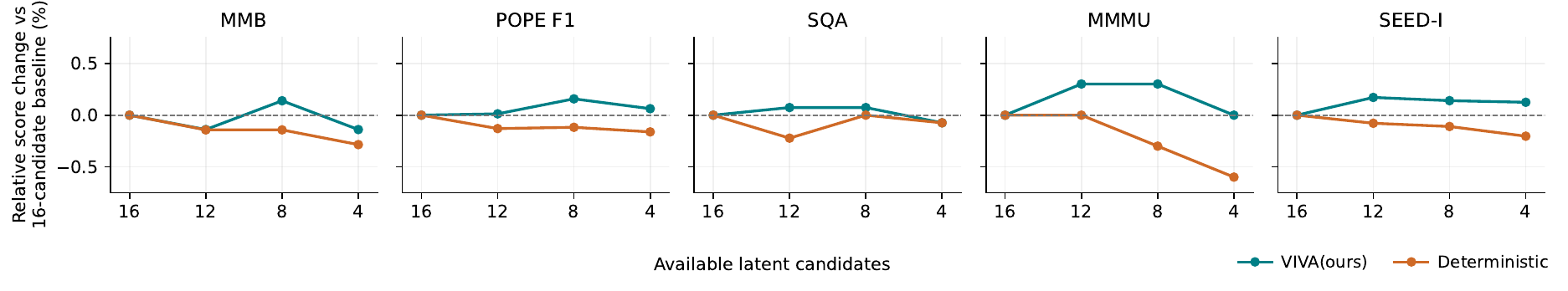}
    \else
        \fbox{\parbox[c][3.5cm][c]{\textwidth}{\centering Figure placeholder}}%
    \fi
    \vspace{-2.5em}
    \captionof{figure}{Ablation study on the number of latent tokens. As the latent token budget decreases, VIVA degrades less than deterministic compression, suggesting that distributional latent training enables each token to retain more information.}
    \label{fig:ablation_latent_num_1x5}
\end{table*}

\begin{table*}[t]
\centering
\scriptsize
\renewcommand{\arraystretch}{0.94}
\setlength{\tabcolsep}{2pt}
\setlength{\aboverulesep}{0.18ex}
\setlength{\belowrulesep}{0.18ex}
\setlength{\cmidrulesep}{0.10ex}
\begin{tabularx}{\textwidth}{>{\raggedright\arraybackslash}p{0.13\textwidth}|*{3}{c}|*{9}{C}|C}
\toprule
Method
& $\mathrm{ELBO}$
& $\mathrm{NTP}_p$
& $\mathrm{KL}_{\mathrm{norm}}$
& GQA
& MMB-EN
& MME
& POPE
& SQA
& VQA$^{\scriptscriptstyle\mathrm{v2}}$
& VQA$^{\scriptscriptstyle\mathrm{T}}$
& MMMU
& SEED
& Rel.$\uparrow$ \\
\midrule
\textbf{VIVA (ours)}
& \cmark & \cmark & \cmark & 60.96 & 61.94 & 1775.99 & 80.71 & 67.48
& 77.25 & 55.98 & 39.32 & 59.52 & \textbf{98.35\%} \\

w/o $\mathrm{KL}_{\mathrm{norm}}$
& \cmark & \cmark &  & 61.09 & 61.51 & 1698.22 & 81.24 & 67.38
& 77.31 & 55.76 & 38.37 & 59.63 & 97.58\% \\

w/o $\mathrm{NTP}_p$
& \cmark &  & \cmark & 61.31 & 60.91 & 1740.84 & 81.88 & 67.28
& 77.21 & 56.00 & 38.25 & 59.20 & 97.75\% \\

Standard ELBO
& \cmark &  &  & 60.55 & 59.71 & 1713.25 & 82.09 & 67.87
& 76.96 & 55.52 & 38.25 & 58.95 & 97.19\% \\
\bottomrule
\end{tabularx}
\caption{Ablation of training objectives on LLaVA-1.5-7B with 64 visual tokens. Prior NTP ($\mathrm{NTP}_p$) directly optimizes answer prediction under the prior, while global latent distribution regularization ($\mathrm{KL}_{\mathrm{norm}}$) anchors the aggregate prior to $\mathcal N(0,I)$. Standard ELBO omits both additions. All other settings are fixed; Rel. is the mean normalized score over nine benchmarks.}
\label{tab:training_objective_ablation}
\vspace{-1em}
\end{table*}

\noindent\textbf{Qwen2.5-VL-7B: Robustness under extreme dynamic compression.}
Under dynamic resolution (Table~\ref{tab:qwen25vl_results}), a 5\% budget leaves only 14--49 tokens per image, causing selection (DivPrune, MMTok) and answer-blind merging (VisionZip) to drop below 75\% relative performance. Conversely, VIVA retains 85.57\% (+11.32\% over MMTok), with the largest gain on fine-grained OCRBench (48.50 vs.\ 30.70). By distilling answer-sufficient semantics into the 16 latent tokens, our variational framework preserves essential visual evidence even when very few raw tokens can be kept.

\subsection{Ablation Studies}
\label{sec:ablation_studies}

We conduct all ablation studies on LLaVA-1.5-7B with a total budget of 64 visual tokens.
All unrelated conditions are held fixed, including training data and budget, the number of latent tokens, and the token selection strategy.

\noindent\textbf{Probabilistic versus deterministic compression.}
We test whether modeling a distribution over compressed visual semantics improves on deterministic point representations.
Table~\ref{tab:compressor_answer_ablation} compares our probabilistic framework with two deterministic controls: a compressor trained with $\mathrm{NTP}_p$ alone, and a variant that additionally aligns question-conditioned and answer-conditioned latent representations through an $\ell_1$ loss.
Our method achieves 98.35\% average relative performance, exceeding the deterministic controls at 97.31\% and 97.28\% by 1.04 and 1.07 percentage points, respectively.
The gaps demonstrate the limitations of deterministic compression in this constrained setting.
In particular, adding answer-conditioned pointwise alignment leaves a similar performance gap, showing that this deterministic use of answer information is insufficient to match our probabilistic framework.
This validates the benefit of our probabilistic compression formulation and its answer-guided variational training for learning compact visual representations. 
Furthermore, as we progressively reduce the number of available latent candidates from 16 to 4 (Fig.~\ref{fig:ablation_latent_num_1x5}), VIVA degrades much more gracefully than deterministic compression across benchmarks.
In terms of Eq.~\eqref{eq:rd}, the $\ell_1$ variant attempts to transfer answer information through a coupling whose rate is undefined, and thus behaves like the zero-rate answer-blind baseline.

\noindent\textbf{Effectiveness of the training objectives.}
We next examine the contributions of prior NTP ($\mathrm{NTP}_p$) and global latent distribution regularization ($\mathrm{KL}_{\mathrm{norm}}$) in Eq.~\eqref{eq:gvtc_objective}.
The standard ELBO contains posterior next-token prediction and posterior--prior KL alignment.
As shown in Table~\ref{tab:training_objective_ablation}, this baseline achieves 97.19\% relative performance.
Adding $\mathrm{NTP}_p$ alone increases the score to 97.58\%, supporting direct task supervision of the prior that supplies the inference-time representation.
Adding $\mathrm{KL}_{\mathrm{norm}}$ alone raises it to 97.75\%, demonstrating the benefit of regularizing the aggregate latent distribution.
The complete objective achieves the highest score of 98.35\%, improving over the standard ELBO by 1.16 percentage points.
Notably, we observe that without $\mathrm{NTP}_p$, the prior latent tokens are rarely selected during inference due to the train--test exposure bias between the posterior and prior pathways, which accounts for the observed performance drop.

\section{Conclusion}
\label{sec:conclusion}

Moving beyond deterministic point estimates, this paper reformulates visual token compression for VLMs as an answer-guided variational inference problem. 
We showed that bridging the asymmetry between answer-aware training and answer-free testing naturally requires a probabilistic latent space. 
To this end, we introduced Visual Variational Token Compression (VIVA). VIVA pairs an answer-conditioned posterior with a question-conditioned prior under a principled dual-path objective and minibatch aggregate regularization, distilling answer-critical semantics while preventing latent collapse and information erasure. 
Across LLaVA-1.5, LLaVA-NeXT, and Qwen2.5-VL, VIVA consistently outperforms existing selection and compression baselines---retaining over 98\% of uncompressed performance while cutting 80\%--88.9\% of visual tokens, demonstrating the power of distributional latent modeling for extreme VLM efficiency.

\section*{LLM Usage Statement}
We declare the assistive use of OpenAI tools in preparing this submission: ChatGPT was used for editing prose and mathematical exposition, checking related work and citations, assisting with experimental analysis, and providing reviewer-style feedback on the manuscript; OpenAI Codex was used to assist with code implementation and data processing scripts; and OpenAI ImageGen was used to refine conceptual illustrations. No LLMs or AI tools were used in formulating the research ideas, hypotheses, claims, or conclusions. The authors take full responsibility for the accuracy, originality, and integrity of all submitted content.

{
    \small
    \bibliographystyle{ieeenat_fullname}
    \bibliography{main}

\begin{thebibliography}{48}
\providecommand{\natexlab}[1]{#1}
\providecommand{\url}[1]{\texttt{#1}}
\expandafter\ifx\csname urlstyle\endcsname\relax
  \providecommand{\doi}[1]{doi: #1}\else
  \providecommand{\doi}{doi: \begingroup \urlstyle{rm}\Url}\fi

\bibitem[Alemi et~al.(2017)Alemi, Fischer, Dillon, and Murphy]{alemi2017deep}
Alexander~A. Alemi, Ian Fischer, Joshua~V. Dillon, and Kevin Murphy.
\newblock Deep variational information bottleneck.
\newblock In \emph{International Conference on Learning Representations (ICLR)}, 2017.

\bibitem[Alemi et~al.(2018)Alemi, Poole, Fischer, Dillon, Saurous, and Murphy]{alemi2018fixing}
Alexander~A. Alemi, Ben Poole, Ian Fischer, Joshua~V. Dillon, Rif~A. Saurous, and Kevin Murphy.
\newblock Fixing a broken {ELBO}.
\newblock In \emph{International Conference on Machine Learning (ICML)}, pages 159--168, 2018.

\bibitem[Alvar et~al.(2025)Alvar, Singh, Akbari, and Zhang]{alvar2025divprune}
Saeed~Ranjbar Alvar, Gursimran Singh, Mohammad Akbari, and Yong Zhang.
\newblock {DivPrune}: Diversity-based visual token pruning for large multimodal models.
\newblock In \emph{Proceedings of the IEEE/CVF Conference on Computer Vision and Pattern Recognition (CVPR)}, pages 9392--9401, 2025.

\bibitem[Bai et~al.(2025)Bai, Chen, Liu, Wang, Ge, Song, Dang, Wang, Wang, Tang, Zhong, Zhu, Yang, Li, Wan, Wang, Ding, Fu, Xu, Ye, Zhang, Xie, Cheng, Zhang, Yang, Xu, and Lin]{bai2025qwen25vl}
Shuai Bai, Keqin Chen, Xuejing Liu, Jialin Wang, Wenbin Ge, Sibo Song, Kai Dang, Peng Wang, Shijie Wang, Jun Tang, Humen Zhong, Yuanzhi Zhu, Mingkun Yang, Zhaohai Li, Jianqiang Wan, Pengfei Wang, Wei Ding, Zheren Fu, Yiheng Xu, Jiabo Ye, Xi Zhang, Tianbao Xie, Zesen Cheng, Hang Zhang, Zhibo Yang, Haiyang Xu, and Junyang Lin.
\newblock {Qwen2.5-VL} technical report.
\newblock \emph{arXiv preprint arXiv:2502.13923}, 2025.

\bibitem[Ball{\'e} et~al.(2017)Ball{\'e}, Laparra, and Simoncelli]{balle2017end}
Johannes Ball{\'e}, Valero Laparra, and Eero~P. Simoncelli.
\newblock End-to-end optimized image compression.
\newblock In \emph{International Conference on Learning Representations (ICLR)}, 2017.

\bibitem[Cao et~al.(2023)Cao, Paranjape, and Hajishirzi]{pumer2023}
Qingqing Cao, Bhargavi Paranjape, and Hannaneh Hajishirzi.
\newblock {P}u{M}er: Pruning and merging tokens for efficient vision language models.
\newblock In \emph{Proceedings of the 61st Annual Meeting of the {A}ssociation for {C}omputational {L}inguistics (Volume 1: Long Papers)}, pages 12890--12903, Toronto, Canada, 2023. Association for Computational Linguistics.

\bibitem[Chen et~al.(2026)Chen, Liu, Wen, Wang, Huang, and Chen]{v2drop2026}
Junjie Chen, Xuyang Liu, Zichen Wen, Yiyu Wang, Siteng Huang, and Honggang Chen.
\newblock Variation-aware vision token dropping for faster large vision-language models.
\newblock In \emph{Proceedings of the IEEE/CVF Conference on Computer Vision and Pattern Recognition (CVPR)}, pages 3489--3499, 2026.

\bibitem[Chen et~al.(2024)Chen, Zhao, Liu, Bai, Lin, Zhou, and Chang]{chen2024fastv}
Liang Chen, Haozhe Zhao, Tianyu Liu, Shuai Bai, Junyang Lin, Chang Zhou, and Baobao Chang.
\newblock An image is worth 1/2 tokens after layer 2: Plug-and-play inference acceleration for large vision-language models.
\newblock In \emph{Proceedings of the European Conference on Computer Vision (ECCV)}, pages 19--35, 2024.

\bibitem[Dai et~al.(2023)Dai, Li, Li, Tiong, Zhao, Wang, Li, Fung, and Hoi]{dai2023instructblip}
Wenliang Dai, Junnan Li, Dongxu Li, Anthony Tiong, Junqi Zhao, Weisheng Wang, Boyang Li, Pascale~N. Fung, and Steven~C. Hoi.
\newblock {InstructBLIP}: Towards general-purpose vision-language models with instruction tuning.
\newblock In \emph{Advances in Neural Information Processing Systems (NeurIPS)}, pages 49250--49267, 2023.

\bibitem[Dong et~al.(2026)Dong, Hu, Zhang, Yin, Fu, and Qian]{dong2026mmtok}
Sixun Dong, Juhua Hu, Mian Zhang, Ming Yin, Yanjie Fu, and Qi Qian.
\newblock {MMTok}: Multimodal coverage maximization for efficient inference of {VLMs}.
\newblock In \emph{International Conference on Learning Representations (ICLR)}, pages 48075--48099, 2026.

\bibitem[Endo et~al.(2025)Endo, Wang, and Yeung-Levy]{feather2025}
Mark Endo, Xiaohan Wang, and Serena Yeung-Levy.
\newblock Feather the throttle: Revisiting visual token pruning for vision-language model acceleration.
\newblock In \emph{Proceedings of the IEEE/CVF International Conference on Computer Vision (ICCV)}, pages 22826--22835, 2025.

\bibitem[Guo et~al.(2025)Guo, Zhai, Jian, Wei, and Zhou]{crop2025}
Jiawei Guo, Feifei Zhai, Pu Jian, Qianrun Wei, and Yu Zhou.
\newblock {CROP}: Contextual region-oriented visual token pruning.
\newblock In \emph{Proceedings of the 2025 Conference on Empirical Methods in Natural Language Processing}, pages 9756--9772, Suzhou, China, 2025. Association for Computational Linguistics.

\bibitem[Hinton and van Camp(1993)]{hinton1993keeping}
Geoffrey~E Hinton and Drew van Camp.
\newblock Keeping the neural networks simple by minimizing the description length of the weights.
\newblock In \emph{Proceedings of the Sixth Annual Conference on Computational Learning Theory (COLT)}, pages 5--13, 1993.

\bibitem[Hoffman and Johnson(2016)]{hoffman2016elbo}
Matthew~D. Hoffman and Matthew~J. Johnson.
\newblock {ELBO} surgery: Yet another way to carve up the variational evidence lower bound.
\newblock In \emph{NIPS Workshop on Advances in Approximate Bayesian Inference}, 2016.

\bibitem[Huang et~al.(2025)Huang, Zhou, and Han]{prunevid2025}
Xiaohu Huang, Hao Zhou, and Kai Han.
\newblock {P}rune{V}id: Visual token pruning for efficient video large language models.
\newblock In \emph{Findings of the {A}ssociation for {C}omputational {L}inguistics: {ACL} 2025}, pages 19959--19973, Vienna, Austria, 2025. Association for Computational Linguistics.

\bibitem[Kim et~al.(2026)Kim, Zhang, Liu, Jung, Lee, and Hong]{kim2026zooprune}
Youngeun Kim, Youjia Zhang, Huiling Liu, Aecheon Jung, Sunwoo Lee, and Sungeun Hong.
\newblock {ZOO-Prune}: Training-free token pruning via zeroth-order gradient estimation in vision-language models.
\newblock In \emph{Proceedings of the IEEE/CVF Conference on Computer Vision and Pattern Recognition (CVPR)}, pages 39572--39582, 2026.

\bibitem[Kingma and Welling(2014)]{kingma2013vae}
Diederik~P. Kingma and Max Welling.
\newblock Auto-encoding variational {Bayes}.
\newblock In \emph{International Conference on Learning Representations (ICLR)}, 2014.

\bibitem[Li et~al.(2026{\natexlab{a}})Li, Duan, Zhang, Ma, Xie, Carneiro, Yaqub, and Wang]{transprune2026}
Ao Li, Yuxiang Duan, Jinghui Zhang, Congbo Ma, Yutong Xie, Gustavo Carneiro, Mohammad Yaqub, and Hu Wang.
\newblock {TransPrune}: Token transition pruning for efficient large vision-language model.
\newblock In \emph{Proceedings of the IEEE/CVF Conference on Computer Vision and Pattern Recognition (CVPR)}, pages 39529--39538, 2026{\natexlab{a}}.

\bibitem[Li et~al.(2026{\natexlab{b}})Li, Zhao, Deng, Wang, and Pajarinen]{objectprune2026}
Guangyuan Li, Rongzhen Zhao, Jinhong Deng, Yanbo Wang, and Joni Pajarinen.
\newblock Object-centric vision token pruning for vision language models.
\newblock In \emph{Proceedings of the IEEE/CVF Conference on Computer Vision and Pattern Recognition (CVPR) Findings}, pages 7040--7049, 2026{\natexlab{b}}.

\bibitem[Li et~al.(2023)Li, Li, Savarese, and Hoi]{li2023blip2}
Junnan Li, Dongxu Li, Silvio Savarese, and Steven Hoi.
\newblock {BLIP-2}: Bootstrapping language-image pre-training with frozen image encoders and large language models.
\newblock In \emph{Proceedings of the International Conference on Machine Learning (ICML)}, pages 19730--19742, 2023.

\bibitem[Li et~al.(2025)Li, Yuan, Liu, Tang, Wang, Qin, Zhu, and Zhang]{li2025tokenpacker}
Wentong Li, Yuqian Yuan, Jian Liu, Dongqi Tang, Song Wang, Jie Qin, Jianke Zhu, and Lei Zhang.
\newblock {TokenPacker}: Efficient visual projector for multimodal {LLM}.
\newblock \emph{International Journal of Computer Vision}, 133:\penalty0 6794--6812, 2025.

\bibitem[Liu et~al.(2023)Liu, Li, Wu, and Lee]{liu2023llava}
Haotian Liu, Chunyuan Li, Qingyang Wu, and Yong~Jae Lee.
\newblock Visual instruction tuning.
\newblock In \emph{Advances in Neural Information Processing Systems (NeurIPS)}, pages 34892--34916, 2023.

\bibitem[Liu et~al.(2024{\natexlab{a}})Liu, Li, Li, and Lee]{liu2024llava15}
Haotian Liu, Chunyuan Li, Yuheng Li, and Yong~Jae Lee.
\newblock Improved baselines with visual instruction tuning.
\newblock In \emph{Proceedings of the IEEE/CVF Conference on Computer Vision and Pattern Recognition (CVPR)}, pages 26296--26306, 2024{\natexlab{a}}.

\bibitem[Liu et~al.(2024{\natexlab{b}})Liu, Li, Li, Li, Zhang, Shen, and Lee]{liu2024llavanext}
Haotian Liu, Chunyuan Li, Yuheng Li, Bo Li, Yuanhan Zhang, Sheng Shen, and Yong~Jae Lee.
\newblock {LLaVA-NeXT}: Improved reasoning, {OCR}, and world knowledge, 2024{\natexlab{b}}.

\bibitem[Liu et~al.(2025)Liu, Wang, Shi, Zhang, Dai, Li, Xiong, and Tian]{meteor2025}
Yuchen Liu, Yaoming Wang, Bowen Shi, Xiaopeng Zhang, Wenrui Dai, Chenglin Li, Hongkai Xiong, and Qi Tian.
\newblock {METEOR}: Multi-encoder collaborative token pruning for efficient vision language models.
\newblock In \emph{Proceedings of the IEEE/CVF International Conference on Computer Vision (ICCV)}, pages 21492--21504, 2025.

\bibitem[Shang et~al.(2025)Shang, Cai, Xu, Lee, and Yan]{shang2025prumerge}
Yuzhang Shang, Mu Cai, Bingxin Xu, Yong~Jae Lee, and Yan Yan.
\newblock {LLaVA-PruMerge}: Adaptive token reduction for efficient large multimodal models.
\newblock In \emph{Proceedings of the IEEE/CVF International Conference on Computer Vision (ICCV)}, pages 22857--22867, 2025.

\bibitem[Shao et~al.(2025)Shao, Wang, Yu, Pan, Yang, Wei, Zhang, Mao, Chen, and Yu]{twig2025}
Zhenwei Shao, Mingyang Wang, Zhou Yu, Wenwen Pan, Yan Yang, Tao Wei, Hongyuan Zhang, Ning Mao, Wei Chen, and Jun Yu.
\newblock Growing a twig to accelerate large vision-language models.
\newblock In \emph{Proceedings of the IEEE/CVF International Conference on Computer Vision (ICCV)}, pages 20064--20074, 2025.

\bibitem[Singh et~al.(2026)Singh, Kandala, Brahma, Liu, and Barsoum]{duet2026}
Aditya~Kumar Singh, Hitesh Kandala, Pratik~Prabhanjan Brahma, Zicheng Liu, and Emad Barsoum.
\newblock {DUET-VLM}: Dual stage unified efficient token reduction for {VLM} training and inference.
\newblock In \emph{Proceedings of the IEEE/CVF Conference on Computer Vision and Pattern Recognition (CVPR)}, pages 17651--17660, 2026.

\bibitem[Sohn et~al.(2015)Sohn, Yan, and Lee]{sohn2015learning}
Kihyuk Sohn, Xinchen Yan, and Honglak Lee.
\newblock Learning structured output representation using deep conditional generative models.
\newblock In \emph{Advances in Neural Information Processing Systems}, pages 3483--3491. Curran Associates, Inc., 2015.

\bibitem[Song et~al.(2026)Song, Zhou, Qu, Li, Wu, Xue, Zhao, Wei, Lu, and Na]{evocomp2026}
Jiafei Song, Fengwei Zhou, Jin Qu, Wenjin~Jason Li, Tong Wu, Gengjian Xue, Zhikang Zhao, Daomin Wei, Yichao Lu, and Bailin Na.
\newblock {EvoComp}: Learning visual token compression for multimodal large language models via semantic-guided evolutionary labeling.
\newblock In \emph{Proceedings of the IEEE/CVF Conference on Computer Vision and Pattern Recognition (CVPR)}, pages 3532--3542, 2026.

\bibitem[Sun et~al.(2026)Sun, Wang, Ma, Xie, Cheng, Tao, and Wang]{ifprune2026}
Guohao Sun, Yufei Wang, Sizhuo Ma, Yuege Xie, Yuting Cheng, Zhiqiang Tao, and Jian Wang.
\newblock {IF-Prune}: Information-flow guided token pruning for efficient vision-language models.
\newblock In \emph{Proceedings of the IEEE/CVF Conference on Computer Vision and Pattern Recognition (CVPR)}, pages 3522--3531, 2026.

\bibitem[Sun et~al.(2025)Sun, Xin, Li, Sun, Lin, and Batista-Navarro]{lvpruning2025}
Yizheng Sun, Yanze Xin, Hao Li, Jingyuan Sun, Chenghua Lin, and Riza Batista-Navarro.
\newblock {LVP}runing: An effective yet simple language-guided vision token pruning approach for multi-modal large language models.
\newblock In \emph{Findings of the {A}ssociation for {C}omputational {L}inguistics: {NAACL} 2025}, pages 4299--4308, Albuquerque, New Mexico, 2025. Association for Computational Linguistics.

\bibitem[Takezoe et~al.(2026)Takezoe, Li, Bo, Hou, Guang, and Long]{takezoe2026learnpruner}
Rinyoichi Takezoe, Yaqian Li, Zi-Hao Bo, Anzhou Hou, Mo Guang, and Kaiwen Long.
\newblock {LearnPruner}: Rethinking attention-based token pruning in vision language models.
\newblock In \emph{International Conference on Learning Representations (ICLR)}, pages 66381--66400, 2026.

\bibitem[Tang et~al.(2025)Tang, Ma, Wang, Li, Zhang, Zhao, Li, and Wang]{covipal2025}
Zicong Tang, Ziyang Ma, Suqing Wang, Zuchao Li, Lefei Zhang, Hai Zhao, Yun Li, and Qianren Wang.
\newblock {C}o{V}i{PAL}: Layer-wise contextualized visual token pruning for large vision-language models.
\newblock In \emph{Findings of the {A}ssociation for {C}omputational {L}inguistics: {EMNLP} 2025}, pages 20701--20714, Suzhou, China, 2025. Association for Computational Linguistics.

\bibitem[Townsend et~al.(2019)Townsend, Bird, and Barber]{townsend2019practical}
James Townsend, Thomas Bird, and David Barber.
\newblock Practical lossless compression with latent variables using bits back coding.
\newblock In \emph{International Conference on Learning Representations (ICLR)}, 2019.

\bibitem[Wang et~al.(2025)Wang, Nie, Ye, Wang, Li, Yu, Lu, and Huang]{dynamicvlm2025}
Han Wang, Yuxiang Nie, Yongjie Ye, Yanjie Wang, Shuai Li, Haiyang Yu, Jinghui Lu, and Can Huang.
\newblock {Dynamic-VLM}: Simple dynamic visual token compression for {VideoLLM}.
\newblock In \emph{Proceedings of the IEEE/CVF International Conference on Computer Vision (ICCV)}, pages 20812--20823, 2025.

\bibitem[Wang et~al.(2026{\natexlab{a}})Wang, Pan, Chen, and Zhu]{wang2025divico}
Xin Wang, Zirui Pan, Hong Chen, and Wenwu Zhu.
\newblock {DiViCo}: Disentangled visual token compression for efficient large vision-language model.
\newblock \emph{IEEE Transactions on Circuits and Systems for Video Technology}, 36\penalty0 (2):\penalty0 1392--1405, 2026{\natexlab{a}}.

\bibitem[Wang et~al.(2026{\natexlab{b}})Wang, Chen, Li, Zhuang, Huang, Li, and Lyu]{unicompress2026}
Ziyao Wang, Chen Chen, Jingtao Li, Weiming Zhuang, Jiabo Huang, Ang Li, and Lingjuan Lyu.
\newblock {UniCompress}: Token compression for unified vision-language understanding and generation.
\newblock In \emph{Proceedings of the IEEE/CVF Conference on Computer Vision and Pattern Recognition (CVPR)}, pages 24663--24674, 2026{\natexlab{b}}.

\bibitem[Wen et~al.(2025)Wen, Gao, Wang, Zhang, Zhang, Li, He, and Zhang]{wen2025dart}
Zichen Wen, Yifeng Gao, Shaobo Wang, Junyuan Zhang, Qintong Zhang, Weijia Li, Conghui He, and Linfeng Zhang.
\newblock Stop looking for ``important tokens'' in multimodal language models: Duplication matters more.
\newblock In \emph{Proceedings of the 2025 Conference on Empirical Methods in Natural Language Processing}, pages 9961--9980. Association for Computational Linguistics, 2025.

\bibitem[Yang et~al.(2025{\natexlab{a}})Yang, Dong, Zhu, Su, Wang, Tian, Chen, Wang, Lu, and Dai]{pvc2025}
Chenyu Yang, Xuan Dong, Xizhou Zhu, Weijie Su, Jiahao Wang, Hao Tian, Zhe Chen, Wenhai Wang, Lewei Lu, and Jifeng Dai.
\newblock {PVC}: Progressive visual token compression for unified image and video processing in large vision-language models.
\newblock In \emph{Proceedings of the IEEE/CVF Conference on Computer Vision and Pattern Recognition (CVPR)}, pages 24939--24949, 2025{\natexlab{a}}.

\bibitem[Yang et~al.(2025{\natexlab{b}})Yang, Sui, Xiao, Huang, Gong, Li, Yan, Bai, Sadayappan, Hu, and Yuan]{topv2025}
Cheng Yang, Yang Sui, Jinqi Xiao, Lingyi Huang, Yu Gong, Chendi Li, Jinghua Yan, Yu Bai, Ponnuswamy Sadayappan, Xia Hu, and Bo Yuan.
\newblock {TopV}: Compatible token pruning with inference time optimization for fast and low-memory multimodal vision language model.
\newblock In \emph{Proceedings of the IEEE/CVF Conference on Computer Vision and Pattern Recognition (CVPR)}, pages 19803--19813, 2025{\natexlab{b}}.

\bibitem[Yang et~al.(2025{\natexlab{c}})Yang, Chen, Tian, Wang, Li, Yu, and Jia]{yang2025visionzip}
Senqiao Yang, Yukang Chen, Zhuotao Tian, Chengyao Wang, Jingyao Li, Bei Yu, and Jiaya Jia.
\newblock {VisionZip}: Longer is better but not necessary in vision language models.
\newblock In \emph{Proceedings of the IEEE/CVF Conference on Computer Vision and Pattern Recognition (CVPR)}, pages 19792--19802, 2025{\natexlab{c}}.

\bibitem[Yao et~al.(2024)Yao, Li, Ren, Wang, Liu, Sun, and Hou]{yao2024deco}
Linli Yao, Lei Li, Shuhuai Ren, Lean Wang, Yuanxin Liu, Xu Sun, and Lu Hou.
\newblock {DeCo}: Decoupling token compression from semantic abstraction in multimodal large language models.
\newblock \emph{arXiv preprint arXiv:2405.20985}, 2024.

\bibitem[Ye et~al.(2025)Ye, Gan, Ge, Zhang, and Tang]{atp2025}
Xubing Ye, Yukang Gan, Yixiao Ge, Xiao-Ping Zhang, and Yansong Tang.
\newblock {ATP-LLaVA}: Adaptive token pruning for large vision language models.
\newblock In \emph{Proceedings of the IEEE/CVF Conference on Computer Vision and Pattern Recognition (CVPR)}, pages 24972--24982, 2025.

\bibitem[Zhang et~al.(2026)Zhang, Guo, Cai, Lv, Fan, Chai, Wang, and Wang]{hybrid2026}
Jusheng Zhang, Xiaoyang Guo, Kaitong Cai, Qinhan Lv, Yijia Fan, Wenhao Chai, Jian Wang, and Keze Wang.
\newblock Hybrid token compression for vision-language models.
\newblock In \emph{Proceedings of the IEEE/CVF Conference on Computer Vision and Pattern Recognition (CVPR)}, pages 31889--31899, 2026.

\bibitem[Zhang et~al.(2025{\natexlab{a}})Zhang, Liu, Li, Lu, Zhang, Pan, She, and Zhang]{zhang2025cdpruner}
Qizhe Zhang, Mengzhen Liu, Lichen Li, Ming Lu, Yuan Zhang, Junwen Pan, Qi She, and Shanghang Zhang.
\newblock Beyond attention or similarity: Maximizing conditional diversity for token pruning in {MLLMs}.
\newblock In \emph{Advances in Neural Information Processing Systems}, 2025{\natexlab{a}}.

\bibitem[Zhang et~al.(2025{\natexlab{b}})Zhang, Fan, Ma, Zheng, Huang, Cheng, Gudovskiy, Okuno, Nakata, Keutzer, and Zhang]{zhang2024sparsevlm}
Yuan Zhang, Chun-Kai Fan, Junpeng Ma, Wenzhao Zheng, Tao Huang, Kuan Cheng, Denis~A Gudovskiy, Tomoyuki Okuno, Yohei Nakata, Kurt Keutzer, and Shanghang Zhang.
\newblock {SparseVLM}: Visual token sparsification for efficient vision-language model inference.
\newblock In \emph{Proceedings of the 42nd International Conference on Machine Learning}, pages 74840--74857. PMLR, 2025{\natexlab{b}}.

\bibitem[Zhao et~al.(2019)Zhao, Song, and Ermon]{zhao2019infovae}
Shengjia Zhao, Jiaming Song, and Stefano Ermon.
\newblock {InfoVAE}: Balancing learning and inference in variational autoencoders.
\newblock In \emph{Proceedings of the AAAI Conference on Artificial Intelligence}, pages 5885--5892, 2019.

\end{thebibliography}
}

\appendix
\clearpage
\setcounter{page}{1}
\maketitlesupplementary


\section{Theoretical Proofs and Analysis}
\label{sec:appendix_proofs}

In this section, we provide formal proofs for
Proposition~\ref{prop:aggregate} and
Proposition~\ref{prop:hybrid_bound} presented in the main text,
followed by the proof of why pathwise reparameterization gradients
are strictly necessary for optimizing our Monte Carlo global
manifold regularizer (Proposition~\ref{prop:reparam}).

\subsection{Proof of Proposition~\ref{prop:aggregate}
(Information Erasure vs.\ Aggregate Anchoring)}
\label{sec:gvtc_proof_aggregate}

Let $X\sim\mathcal{D}(x)$ denote the conditioning input
$x=(q,v)$, $Z\mid X=x\sim p_\theta(z\mid x)$ be the latent
variable under the conditional prior, and
$\bar{p}_\theta(z)
=\mathbb{E}_{\mathcal{D}(x)}[p_\theta(z\mid x)]$
be the induced marginal (aggregate) prior.
For any positive reference density $p_0(z)$
(specifically $p_0(z)=\mathcal{N}(0,I)$)
with finite expectations, we prove:
\begin{equation}
\begin{aligned}
&\mathbb{E}_{X\sim\mathcal{D}(x)}
 \bigl[
 D_{\mathrm{KL}}\bigl(
 p_\theta(z\mid X)\,\|\,p_0(z)
 \bigr)
 \bigr]
\\
&\qquad =
 I_\theta(X;Z)
 +D_{\mathrm{KL}}\bigl(
 \bar{p}_\theta(z)\,\|\,p_0(z)
 \bigr).
\end{aligned}
\tag{A1}
\label{eq:app_prop1}
\end{equation}

\noindent\textbf{Proof.}
By definition of the KL divergence under the joint distribution
$\mathcal{D}(x)p_\theta(z\mid x)$, we add and subtract the
log aggregate density $\log\bar{p}_\theta(Z)$ inside the
expectation:
\begin{equation}
\begin{aligned}
&\mathbb{E}_{X\sim\mathcal{D}(x)}
 \bigl[
 D_{\mathrm{KL}}\bigl(
 p_\theta(z\mid X)\,\|\,p_0(z)
 \bigr)
 \bigr]
\\
&= \mathbb{E}_{X,Z}
   \left[
   \log\frac{p_\theta(Z\mid X)}{p_0(Z)}
   \right]
\\
&= \mathbb{E}_{X,Z}
   \left[
   \log\frac{p_\theta(Z\mid X)}{\bar{p}_\theta(Z)}
   \right]
\\
&\quad
   +\mathbb{E}_{X,Z}
   \left[
   \log\frac{\bar{p}_\theta(Z)}{p_0(Z)}
   \right]
\\
&= I_\theta(X;Z)
   +\mathbb{E}_{Z\sim\bar{p}_\theta}
   \left[
   \log\frac{\bar{p}_\theta(Z)}{p_0(Z)}
   \right]
\\
&= I_\theta(X;Z)
   +D_{\mathrm{KL}}\bigl(
   \bar{p}_\theta(z)\,\|\,p_0(z)
   \bigr),
\end{aligned}
\tag{A2}
\label{eq:app_prop1_proof}
\end{equation}
where the third equality uses the definition of mutual
information $I_\theta(X;Z)$ and the fact that the marginal
distribution of $Z$ under
$\mathcal{D}(x)p_\theta(z\mid x)$ is
$\bar{p}_\theta(z)$~\cite{hoffman2016elbo,zhao2019infovae}.
\hfill$\square$

\noindent\textbf{Minibatch Surrogate Analysis.}
In practice, we evaluate the aggregate prior over a minibatch
$\mathcal{B}=\{x_i\}_{i=1}^M$.
Let $J\sim\mathrm{Uniform}\{1,\ldots,M\}$ be a random batch
index and $Z\mid J=i\sim p_\theta(z\mid x_i)$.
Applying Proposition~\ref{prop:aggregate} to this finite
empirical distribution yields:
\begin{equation}
\begin{aligned}
&\frac{1}{M}\sum_{i=1}^{M}
 D_{\mathrm{KL}}\bigl(
 p_\theta(z\mid x_i)\,\|\,p_0(z)
 \bigr)
\\
&\qquad =
 I(J;Z\mid\mathcal{B})
\\
&\qquad\quad
 +D_{\mathrm{KL}}\bigl(
 \widetilde{p}_\theta(z)\,\|\,p_0(z)
 \bigr).
\end{aligned}
\tag{A3}
\end{equation}
Thus, our minibatch regularizer
$D_{\mathrm{KL}}(\widetilde{p}_\theta\|p_0)$
exactly strips away the within-batch mutual information
penalty $I(J;Z\mid\mathcal{B})$, allowing each sample $x_i$
in the batch to maintain a distinct representation.
Furthermore, if minibatches are sampled i.i.d.\ such that
$\mathbb{E}_{\mathcal{B}}[\widetilde{p}_\theta]
=\bar{p}_\theta$,
the convexity of the KL divergence in its first argument implies
\[
\begin{aligned}
&\mathbb{E}_{\mathcal{B}}
 \bigl[
 D_{\mathrm{KL}}(\widetilde{p}_\theta\|p_0)
 \bigr]
\\
&\qquad\ge
 D_{\mathrm{KL}}(\bar{p}_\theta\|p_0).
\end{aligned}
\]
Minimizing the minibatch aggregate KL therefore minimizes
a valid upper bound on the population aggregate KL.

\subsection{Proof of Proposition~\ref{prop:hybrid_bound}
(Dual-Path Variational Bound)}
\label{sec:gvtc_proof_hybrid}

Fix a training example $(x,a)$.
To simplify notation, let $P(z)=p_\theta(z\mid x)$,
$Q(z)=q_\phi(z\mid a,x)$, and
$f(z)=f_\Theta(a\mid x,z)>0$,
where both paths share the exact same decoder and selection
rule $\mathcal{C}_B(x,z)$.
Let the marginal likelihood, exact negative log-likelihood,
and exact posterior be denoted by:
\begin{equation}
\begin{aligned}
m
&= P_\Theta(a\mid x)
 = \int P(z)f(z)\,dz,
\\
\ell(x,a)
&= -\log m,
\\
P_\Theta^*(z)
&= \frac{P(z)f(z)}{m}.
\end{aligned}
\tag{A4}
\end{equation}
Recall that
$\mathrm{NTP}_p=\mathbb{E}_P[-\log f(Z)]$,
$\mathrm{NTP}_q=\mathbb{E}_Q[-\log f(Z)]$,
and $C=D_{\mathrm{KL}}(Q\|P)$.

\noindent\textbf{Proof.}
First, we evaluate the exact KL divergences from both $P$
and $Q$ to the true posterior $P_\Theta^*$:
\begin{equation}
\begin{aligned}
&D_{\mathrm{KL}}\bigl(P\,\|\,P_\Theta^*\bigr)
\\
&\quad =
 \mathbb{E}_P
 \left[
 \log\frac{P(Z)m}{P(Z)f(Z)}
 \right]
\\
&\quad =
 \mathbb{E}_P[-\log f(Z)]+\log m
\\
&\quad =
 \mathrm{NTP}_p-\ell(x,a),
\\[0.5ex]
&D_{\mathrm{KL}}\bigl(Q\,\|\,P_\Theta^*\bigr)
\\
&\quad =
 \mathbb{E}_Q
 \left[
 \log\frac{Q(Z)m}{P(Z)f(Z)}
 \right]
\\
&\quad =
 \mathbb{E}_Q[-\log f(Z)]
\\
&\qquad
 +\mathbb{E}_Q
 \left[
 \log\frac{Q(Z)}{P(Z)}
 \right]
 +\log m
\\
&\quad =
 \mathrm{NTP}_q+C-\ell(x,a).
\end{aligned}
\tag{A5}
\label{eq:app_two_gaps}
\end{equation}
Rearranging Eq.~\eqref{eq:app_two_gaps} gives
\[
\begin{aligned}
\mathrm{NTP}_p
&=\ell(x,a)
 +D_{\mathrm{KL}}(P\|P_\Theta^*),
\\
\mathrm{NTP}_q+C
&=\ell(x,a)
 +D_{\mathrm{KL}}(Q\|P_\Theta^*).
\end{aligned}
\]
Because KL divergence is non-negative, both
$\mathrm{NTP}_p\ge\ell(x,a)$ and
$\mathrm{NTP}_q+C\ge\ell(x,a)$
hold individually~\cite{sohn2015learning}.

Next, let $\eta=\omega/(1+\omega)\in(0,1)$,
so $1-\eta=1/(1+\omega)$.
We rewrite the per-sample loss inside
$\mathcal{L}_{\mathrm{VIVA}}$ as:
\begin{equation}
\begin{aligned}
&\frac{\mathrm{NTP}_p+\omega\,\mathrm{NTP}_q}{1+\omega}
 +\beta C
\\
&= (1-\eta)\mathrm{NTP}_p
   +\eta(\mathrm{NTP}_q+C)
\\
&\quad
   +(\beta-\eta)C
\\
&= (1-\eta)
   \bigl[
   \ell(x,a)+D_{\mathrm{KL}}(P\|P_\Theta^*)
   \bigr]
\\
&\quad
   +\eta
   \bigl[
   \ell(x,a)+D_{\mathrm{KL}}(Q\|P_\Theta^*)
   \bigr]
\\
&\quad
   +(\beta-\eta)C
\\
&= \ell(x,a)
   +(1-\eta)D_{\mathrm{KL}}(P\|P_\Theta^*)
\\
&\quad
   +\eta D_{\mathrm{KL}}(Q\|P_\Theta^*)
\\
&\quad
   +(\beta-\eta)D_{\mathrm{KL}}(Q\|P).
\end{aligned}
\tag{A6}
\end{equation}
Taking the empirical average
$\langle\cdot\rangle_{\mathcal{B}}$
over the minibatch and adding the global regularizer
$\lambda D_{\mathrm{KL}}(\widetilde{p}_\theta\|p_0)$
yields Eq.~\eqref{eq:gvtc_hybrid}.
Since $1-\eta>0$, $\eta>0$, and every KL divergence is
non-negative, whenever $\beta\ge\eta$ and $\lambda\ge0$,
every residual term is non-negative, guaranteeing
$\mathcal{L}_{\mathrm{VIVA}}
\ge\langle\ell(x,a)\rangle_{\mathcal{B}}$.
\hfill$\square$

\subsection{Role of the Reparameterization Trick in the
Monte Carlo KL Estimator}
\label{sec:gvtc_proof_reparam}

Recall from Section~\ref{sec:gvtc_training} that the empirical aggregate prior
$\widetilde{p}_\theta(z)
=\frac{1}{M}\sum_{i=1}^{M}p_\theta(z\mid x_i)$
is regularized toward $p_0(z)=\mathcal{N}(0,I)$ via the
Monte Carlo estimator in Eq.~\eqref{eq:gvtc_mc}:
\begin{equation}
\begin{aligned}
&\widehat{\mathrm{KL}}_{\mathrm{norm}}(\mathcal{B})
\\
&\quad =
 \frac{1}{S}\sum_{s=1}^{S}
 \left[
 \log\widetilde{p}_\theta\bigl(z^{(s)}\bigr)
 -\log p_0\bigl(z^{(s)}\bigr)
 \right].
\end{aligned}
\tag{A7}
\end{equation}
Here we formally prove why differentiating through the
reparameterized samples $z^{(s)}$ is essential for obtaining
a unbiased gradient signal with respect to $\theta$.

\begin{proposition}[Necessity of Pathwise Gradients for Mixture KL]
\label{prop:reparam}
If the Monte Carlo samples
$z^{(s)}\sim\widetilde{p}_\theta(z)$
in Eq.~\eqref{eq:gvtc_mc} are drawn without
reparameterization (i.e., detached such that
$\nabla_\theta z^{(s)}=0$),
the expected gradient of the estimator vanishes identically:
\[
\mathbb{E}
\left[
\nabla_\theta
\widehat{\mathrm{KL}}_{\mathrm{norm}}^{\mathrm{detach}}
\right]
=0.
\]
Conversely, under standard differentiation-under-the-expectation
conditions, reparameterizing each mixture component yields an
unbiased pathwise estimator of
$\nabla_\theta D_{\mathrm{KL}}(\widetilde{p}_\theta\|p_0)$.
\end{proposition}

\noindent\textbf{Proof.}
\emph{Case 1: Without reparameterization (detached samples).}
Suppose $z^{(s)}\sim\widetilde{p}_\theta(z)$ are treated
as constants with respect to $\theta$ during
backpropagation ($\nabla_\theta z^{(s)}=0$).
Taking the expectation of the resulting gradient estimator
yields solely the direct parameter derivative of the
log-density (the score function):
\begin{equation}
\begin{aligned}
&\mathbb{E}_{z\sim\widetilde{p}_\theta}
 \left[
 \nabla_\theta
 \widehat{\mathrm{KL}}_{\mathrm{norm}}^{\mathrm{detach}}
 \right]
\\
&= \mathbb{E}_{z\sim\widetilde{p}_\theta}
   \bigl[
   \nabla_\theta\log\widetilde{p}_\theta(z)
   -\nabla_\theta\log p_0(z)
   \bigr]
\\
&= \int
   \widetilde{p}_\theta(z)
   \nabla_\theta\log\widetilde{p}_\theta(z)\,dz
\\
&= \int
   \widetilde{p}_\theta(z)
   \frac{\nabla_\theta\widetilde{p}_\theta(z)}
        {\widetilde{p}_\theta(z)}\,dz
\\
&= \nabla_\theta
   \int\widetilde{p}_\theta(z)\,dz
\\
&= \nabla_\theta(1)=0,
\end{aligned}
\tag{A8}
\label{eq:app_score_zero}
\end{equation}
where we used the fact that $p_0(z)$ is independent of
$\theta$.
Because the expected score function of any normalized
density is identically zero, omitting reparameterization
yields a degenerate estimator with zero learning signal
and only finite-sample Monte Carlo variance.

\emph{Case 2: With reparameterization (pathwise gradients).}
Sampling from the uniform mixture
$\widetilde{p}_\theta(z)$ is equivalent to drawing
$i\sim\mathrm{Uniform}\{1,\ldots,M\}$
and reparameterizing the $i$-th Gaussian component as
\[
z_i(\epsilon;\theta)
=
\mu_{p,i}(\theta)
+\sigma_{p,i}(\theta)\odot\epsilon,
\]
with $\epsilon\sim\mathcal{N}(0,I)$.
For brevity, write $z_i=z_i(\epsilon;\theta)$ and
$\mathbb{E}_\epsilon
=\mathbb{E}_{\epsilon\sim\mathcal{N}(0,I)}$.
Under this transformation, the exact KL divergence is an
expectation over a parameter-free base distribution:
\begin{equation}
\begin{aligned}
&D_{\mathrm{KL}}(\widetilde{p}_\theta\,\|\,p_0)
\\
&\quad =
 \frac{1}{M}\sum_{i=1}^{M}
 \mathbb{E}_\epsilon
 \left[
 \log\widetilde{p}_\theta(z_i)
 -\log p_0(z_i)
 \right].
\end{aligned}
\tag{A9}
\end{equation}
Notice that the integrand depends on $\theta$ both explicitly
through the mixture density $\widetilde{p}_\theta(\cdot)$
and implicitly through the sample location
$z_i(\epsilon;\theta)$.
Define the log-density ratio
\[
h_\theta(z)
=
\log\widetilde{p}_\theta(z)-\log p_0(z).
\]
Applying the multivariable chain rule (total derivative)
gives the exact gradient:
\begin{equation}
\begin{aligned}
&\nabla_\theta
 D_{\mathrm{KL}}(\widetilde{p}_\theta\,\|\,p_0)
\\
&= \frac{1}{M}\sum_{i=1}^{M}
   \mathbb{E}_\epsilon
   \left[
   \bigl(\nabla_\theta z_i\bigr)^\top
   \nabla_z h_\theta(z_i)
   \right]
\\
&\quad
   +\underbrace{
   \mathbb{E}_{z\sim\widetilde{p}_\theta}
   \left[
   \left.
   \nabla_\theta\log\widetilde{p}_\theta(z)
   \right|_{z\ \mathrm{fixed}}
   \right]
   }_{=\,0}.
\end{aligned}
\tag{A10}
\end{equation}
The second term vanishes by Eq.~\eqref{eq:app_score_zero}.
Thus, under standard differentiation-under-the-expectation
conditions, differentiating through the reparameterized samples
provides an unbiased gradient estimator.
\hfill$\square$

\section{Greedy Complementary Evidence Selection}
\label{app:gvtc_algorithm}
To construct the $B$-token interface $\mathcal{C}_B(x,z)$ in Eq.~\eqref{eq:gvtc_interface}, the selection rule spends the budget on a mixture of projected latent tokens $g(z)$ and raw visual tokens $v$ by conditioning on the coverage accumulated so far rather than on saliency alone. Latent and raw visual tokens are selected jointly under a shared budget, with each new token adding coverage beyond that of the tokens already selected. Following MMTok~\cite{dong2026mmtok}, we construct coverage targets $\{\tilde{u}_r\}_{r=1}^{|q|+N}$ by combining question token embeddings with all projected visual tokens $v$ in the LLM embedding space, measuring both question relevance and spatial-semantic image coverage. For any candidate token $y\in\mathbb{R}^d$ in the pool $\mathcal{Y}(x,z)=\{g(z)_k\}_{k=1}^{K}\cup\{v_j\}_{j=1}^{N}$, its normalized coverage on target $r$ (with weight $w_r\ge 0$ and temperature $\tau_r>0$) is defined as
\begin{equation}
c_r(y)
= w_r \,\frac{\exp\big(\cos(\tilde{u}_r, y)/\tau_r\big)}{\sum_{j=1}^{N}\exp\big(\cos(\tilde{u}_r, v_j)/\tau_r\big)}.
\tag{A11}\label{eq:gvtc_coverage}
\end{equation}
Let $|q|$ and $N$ denote the numbers of question tokens and raw visual tokens, respectively. For question targets, we use $w_r=1/|q|$ and $\tau_r=0.02$; for visual targets, we use $w_r=0.5/N$ and $\tau_r=0.2$.
From $\mathcal{Y}(x,z)$, we greedily select $B$ tokens by iteratively adding the token that maximizes the marginal coverage gain $\sum_{r}[c_r(y)-b_r]_+$, where $b_r$ tracks the best coverage achieved so far on target $r$ and $[u]_+=\max(u,0)$, as summarized in Algorithm~\ref{alg:gvtc_selection}.

\begin{algorithm}[h]
  \caption{Greedy complementary evidence selection}
  \label{alg:gvtc_selection}
  \begin{algorithmic}[1]
    \Require Projected latent tokens $g(z)=\{g(z)_k\}_{k=1}^{K}$, vision tokens $v=\{v_j\}_{j=1}^{N}$, token budget $B$, question token embeddings $q$
    \Ensure Selected set $S(x,z)$ (size $B$)
    \State $\mathcal{Y}(x,z) \gets \{g(z)_k\}_{k=1}^{K} \cup \{v_j\}_{j=1}^{N}$
    \State $S \gets \varnothing$, \quad $b_r \gets 0$ for all targets $r$
    \For{$t=1,\ldots,B$}
      \State $y^{\star} \gets \displaystyle\arg\max_{y\in\mathcal{Y}(x,z)\setminus S}\; \sum_{r=1}^{|q|+N}\big[c_r(y)-b_r\big]_+$
      \State $S \gets S\cup\{y^{\star}\}$
      \State $b_r \gets \max\{b_r,\,c_r(y^{\star})\}$ for all targets $r$
    \EndFor
    \State \Return $S$ (keeping original order within selected $v$ and index order within selected $g(z)$)
  \end{algorithmic}
\end{algorithm}

\begin{table*}[t]
\centering
\footnotesize
\renewcommand{\arraystretch}{1.05}
\setlength{\tabcolsep}{3.5pt}
\begin{tabular}{l|cccccc}
\toprule
\textbf{Method}
& \textbf{Token}
& \textbf{TFLOPs}
& \begin{tabular}[c]{@{}c@{}}\textbf{Prefill Time}\\ \textbf{(ms)}\end{tabular}
& \begin{tabular}[c]{@{}c@{}}\textbf{Total Time}\\ \textbf{(ms)}\end{tabular}
& \begin{tabular}[c]{@{}c@{}}\textbf{KV Cache}\\ \textbf{(MB)}\end{tabular}
& \begin{tabular}[c]{@{}c@{}}\textbf{GPU Memory}\\ \textbf{(GB)}\end{tabular} \\
\midrule
LLaVA-1.5-7B
& 576
& 9.47 {\scriptsize(1.0$\times$)}
& 89.5 {\scriptsize(1.0$\times$)}
& 550.0 {\scriptsize(1.0$\times$)}
& 350.6 {\scriptsize(1.0$\times$)}
& 14.54 {\scriptsize(1.0$\times$)} \\
\midrule
\multirow{2}{*}{+ Ours}
& 128
& 3.46 {\scriptsize(2.7$\times$)}
& 60.2 {\scriptsize(1.5$\times$)}
& 490.1 {\scriptsize(1.1$\times$)}
& 115.7 {\scriptsize(3.0$\times$)}
& 14.45 {\scriptsize(1.0$\times$)} \\
& 64
& 2.18 {\scriptsize(4.3$\times$)}
& 45.1 {\scriptsize(2.0$\times$)}
& 461.0 {\scriptsize(1.2$\times$)}
& 65.4 {\scriptsize(5.4$\times$)}
& 14.45 {\scriptsize(1.0$\times$)} \\
\midrule
LLaVA-NeXT-7B
& 2880
& 35.91 {\scriptsize(1.0$\times$)}
& 324.1 {\scriptsize(1.0$\times$)}
& 926.1 {\scriptsize(1.0$\times$)}
& 1231.1 {\scriptsize(1.0$\times$)}
& 16.01 {\scriptsize(1.0$\times$)} \\
\midrule
\multirow{2}{*}{+ Ours}
& $\le$640
& 11.85 {\scriptsize(3.0$\times$)}
& 227.7 {\scriptsize(1.4$\times$)}
& 696.5 {\scriptsize(1.3$\times$)}
& 376.5 {\scriptsize(3.3$\times$)}
& 14.82 {\scriptsize(1.1$\times$)} \\
& $\le$160
& 5.42 {\scriptsize(6.6$\times$)}
& 91.3 {\scriptsize(3.5$\times$)}
& 526.5 {\scriptsize(1.8$\times$)}
& 130.6 {\scriptsize(9.4$\times$)}
& 14.61 {\scriptsize(1.1$\times$)} \\
\midrule
Qwen2.5-VL-7B
& 354
& 7.52 {\scriptsize(1.0$\times$)}
& 147.5 {\scriptsize(1.0$\times$)}
& 704.4 {\scriptsize(1.0$\times$)}
& 24.4 {\scriptsize(1.0$\times$)}
& 16.97 {\scriptsize(1.0$\times$)} \\
\midrule
\multirow{2}{*}{+ Ours}
& 5\%
& 3.14 {\scriptsize(2.4$\times$)}
& 111.6 {\scriptsize(1.3$\times$)}
& 664.6 {\scriptsize(1.1$\times$)}
& 5.1 {\scriptsize(4.8$\times$)}
& 17.01 {\scriptsize(1.0$\times$)} \\
& 10\%
& 3.40 {\scriptsize(2.2$\times$)}
& 114.7 {\scriptsize(1.3$\times$)}
& 636.8 {\scriptsize(1.1$\times$)}
& 6.1 {\scriptsize(4.0$\times$)}
& 17.01 {\scriptsize(1.0$\times$)} \\
\bottomrule
\end{tabular}
\caption{Computational efficiency comparison on LLaVA-1.5-7B, LLaVA-NeXT-7B, and Qwen2.5-VL-7B. We report total TFLOPs, prefill and total generation time, KV cache size, and peak GPU memory per example. Parenthesized values give the improvement relative to the corresponding uncompressed baseline.}
\label{tab:efficiency}
\vspace{-1em}
\end{table*}

\begin{table*}[t]
    \centering
    \scriptsize
    \renewcommand{\arraystretch}{0.94}
    \setlength{\tabcolsep}{2pt}
    \begin{tabularx}{\textwidth}{
        >{\raggedright\arraybackslash}p{0.28\textwidth}
        |*{10}{C}|C
    }
    \toprule
    Method
    & Tokens
    & GQA
    & MMB-EN
    & MME
    & POPE
    & SQA
    & VQA$^{\scriptscriptstyle\mathrm{v2}}$
    & VQA$^{\scriptscriptstyle\mathrm{T}}$
    & MMMU
    & SEED
    & Rel.$\uparrow$ \\
    \midrule
    Deterministic ($\mathrm{NTP}_p$)
    & 64 & 60.38 & 60.48 & 1729.04 & 82.02 & 67.67
    & 77.15 & 55.58 & 37.78 & 59.32 & 97.31\% \\

    Deterministic + answer $\ell_1$
    & 64 & 60.96 & 60.05 & 1724.94 & 82.29 & 67.48
    & 76.96 & 55.38 & 37.78 & 59.43 & 97.28\% \\

    \quad + additive noise
    & 64 & 60.82 & 59.19 & 1750.56 & 81.81 & 67.38
    & 77.10 & 55.46 & 37.66 & 59.14 & 97.13\% \\

    \quad + orthogonality loss
    & 64 & 60.55 & 59.45 & 1731.30 & 81.77 & 67.67
    & 77.10 & 55.70 & 38.49 & 59.71 & 97.45\% \\
    \midrule
    \textbf{VIVA (ours)}
    & 64 & 60.96 & 61.94 & 1775.99 & 80.71 & 67.48
    & 77.25 & 55.98 & 39.32 & 59.52 & \textbf{98.35\%} \\
    \bottomrule
    \end{tabularx}
    \caption{
        Supplementary compressor ablations on LLaVA-1.5-7B with
        64 visual tokens. The two additional variants build on the
        deterministic compressor with answer-guided $\ell_1$ alignment.
        Rel.\ is the mean normalized score over the nine benchmarks.
    }
    \vspace{-10pt}
    \label{tab:supplementary_compressor_ablation}
\end{table*}

\section{Computational Efficiency}
\paragraph{Evaluation protocol.}
All rows are evaluated under the same protocol. We run on a single PPU-810e device with half-precision weights, batch size 1, and 16 latent tokens. Each measurement uses 300 balanced POPE questions, with 20 warmup runs followed by 3 timing repeats. We report input token count, total TFLOPs, prefill time, total generation time, KV-cache size, and peak GPU memory per example.

\paragraph{Analysis.}
Gains concentrate on prefill, not end-to-end latency: the prefill speedup consistently exceeds the total-time speedup (1.3$\times$ vs.\ 1.1$\times$ on Qwen2.5-VL; 3.5$\times$ vs.\ 1.8$\times$ on LLaVA-NeXT), because the decode is dominated by per-step autoregressive overhead that a shorter prompt cannot remove. Compression therefore pays off most in prefill-heavy workloads such as multi-turn or many-image inference. The 5\%--10\% token retention rate on Qwen2.5-VL translates into only 2.2--2.4$\times$ FLOP savings, since visual tokens are a minority of the sequence under dynamic resolution and the compressor itself adds routing overhead; this also explains the negligible gain from tightening 10\% to 5\%. Finally, peak GPU memory stays nearly flat on LLaVA-1.5 and Qwen2.5-VL, as the compressor's own parameters offset the saved KV storage---the memory benefit of compression is larger KV capacity for long contexts and large batches, not lower per-sample peak usage.


\section{Implementation Details}
\label{app:implementation_details}

\paragraph{Training data and optimization.}
We train on LLaVA-665K after excluding text-only examples.
We freeze the vision encoder (ViT) and jointly fine-tune the language
model, the multimodal projector, and the VIVA compressor.
We train for 5{,}000 optimizer steps using AdamW
, with a learning rate of $10^{-6}$, cosine
decay, a warmup ratio of $0.03$, and no weight decay.
Training uses 8 PPU-810e accelerators, with two examples per device
and 16 gradient accumulation steps, for an effective batch size
of $256$ examples per optimizer step.
For the training objective in Eq.~(11), we fix $\lambda = 10^{-6}$. For $\omega$ and $\beta$, we evaluate $\{10^{-4}, 10^{-5}, 10^{-6}\}$ and select $10^{-6}$ for both, as it achieves the best performance.

\paragraph{Latent configuration.}
The compressor produces $K=16$ candidate latent tokens, each with
dimension $d_z=2{,}048$.
During training, both the prior and posterior paths draw latent
samples using Gaussian reparameterization. At inference, we discard
the posterior and use the prior means without sampling.
The Monte Carlo estimate of the aggregate KL regularizer uses
$S=100$ samples.

\paragraph{Token budgets across backbones.}
All three backbones share the budgeted interface $\mathcal{C}_B$ of
Sec.~\ref{sec:interface}, which draws $B$ tokens from the combined
candidate pool of $K{=}16$ latent and $N$ raw visual tokens; the
backbones differ only in how $N$, and hence $B$, is determined per
image. On \textbf{LLaVA-1.5}, every image yields a fixed pool of
$N{=}576$ raw tokens, so $B\in\{192,128,64\}$ is a constant per-image
total. On \textbf{LLaVA-NeXT}, multi-crop preprocessing tiles each
image into up to five sub-images of $576$ tokens each ($N\le2{,}880$),
and the budget scales with the actual sub-image count:
$B\in\{640,320,160\}$ caps an image at the five-sub-image maximum,
while an image with fewer sub-images is capped proportionally lower.
Selection remains global over the entire flattened pool; the
sub-images only determine the cap, not how tokens are distributed
among them. On \textbf{Qwen2.5-VL}, dynamic resolution makes $N$
image-dependent, so the budget is a ratio $r\in\{20\%,10\%,5\%\}$ of $N$.

\section{Supplementary Experiments}
\label{app:supplementary_compressor_ablation}

To further verify that the gains of VIVA stem from answer-guided variational compression rather than simple stochastic regularization or geometric feature decorrelation, we evaluate two additional deterministic controls on LLaVA-1.5-7B with $B = 64$ tokens in Table~\ref{tab:supplementary_compressor_ablation}.

\textbf{Effect of unlearned noise injection.}
A natural hypothesis is that VIVA's improvement over deterministic compression comes merely from injecting stochasticity during training, which could act as a regularizer preventing the language model from overfitting to fragile point estimates. To test this, we add noise sampled from a fixed standard normal distribution $\epsilon \sim \mathcal{N}(0, I)$ directly to the deterministic latent representations during training. 
As shown in Table~\ref{tab:supplementary_compressor_ablation}, this degrades the mean normalized score from $97.28\%$ to $97.13\%$. It even falls below the answer-blind deterministic baseline ($97.31\%$). We also observe noticeable drops on held-out multimodal benchmarks. For example, MMB-EN decreases from $60.05$ to $59.19$, and SEED drops from $59.43$ to $59.14$. 
These results confirm that raw, unlearned randomness does not help deterministic compression. Instead, it corrupts point-estimate features. 

\textbf{Effect of explicit orthogonality regularization.}
In Section~1, we observed that deterministic compressors suffer from severe query redundancy, where compressed tokens collapse onto similar directions. Another plausible alternative is to retain deterministic point estimates while adding an explicit diversity constraint---specifically, minimizing the mean absolute pairwise cosine similarity across all $K$ latent tokens as an orthogonality loss. While this slightly improves the overall score from $97.28\%$ to $97.45\%$, it still trails VIVA by $0.90$ percentage points. This demonstrates that merely enforcing geometric separation among deterministic tokens is insufficient: orthogonality prevents tokens from collapsing onto the same direction, but it cannot tell the compressor \emph{what} answer-critical visual evidence to encode.
By contrast, VIVA uses an answer-aware posterior and distributional alignment to guide the answer-free prior toward representations useful for answer prediction.

\end{document}